\documentclass[journal,twoside,web]{ieeecolor}

\usepackage{graphicx}
\usepackage{generic}
\usepackage{cite}
\usepackage{amsmath,amssymb,amsfonts}
\usepackage{multirow}
\usepackage{graphicx}
\usepackage{epstopdf}
\makeatletter
\let\IEEEproof\proof
\let\IEEEendproof\endproof
\let\proof\@undefined
\let\endproof\@undefined
\makeatother

\usepackage{amsthm}
\let\proof\IEEEproof
\let\endproof\IEEEendproof
\newtheorem{proposition}{Proposition}
\usepackage{graphicx}
\usepackage{epstopdf}
\usepackage{graphicx}
\usepackage{algorithm,algorithmic}
\usepackage{hyperref}

\def\BibTeX{{\rm B\kern-.05em{\sc i\kern-.025em b}\kern-.08em
    T\kern-.1667em\lower.7ex\hbox{E}\kern-.125emX}}
\begin{document}
\title{Compact Ordinal Interfaces for Monotone-Invariant Cross-Domain Transfer in Chest X-Ray Vision-Language Models}

\author{Eman Ali, Sathira Silva, Muhammad Ibraheem Siddiqui, and Muhammad Haris Khan%
\thanks{Manuscript received December 2026.}
\thanks{Eman Ali is the corresponding author with Alexandria University, Alexandria, Egypt (e-mail: eman.ali@alexu.edu.eg).}
\thanks{Sathira Silva, Muhammad Ibraheem Siddiqui, and Muhammad Haris Khan are with Mohamed bin Zayed University of Artificial Intelligence, Abu Dhabi, United Arab Emirates (e-mail: sathira.silva@mbzuai.ac.ae; muhammad.siddiqui@mbzuai.ac.ae; haris.khan@mbzuai.ac.ae).}}

\maketitle

\begin{abstract}
Cross-domain chest radiograph analysis with frozen medical vision-language models (VLMs) remains sensitive to acquisition shifts and intensity-calibration differences across institutions. We present Monotone-Order Structural Sketch (MOSS), a compact ordinal canonicalization front end that compresses dense Neighborhood-Consistent Binary Transformation (NCBT) representations from 224 to 25 channels via sparse 32-comparison spatial stencil sampling, 12 pooled directional and radial statistics, five quadratic ordinal projection coefficients ($d_{\mathrm{poly}}=2$), and eight fine-scale comparison channels. MOSS preserves exact mathematical invariance under strictly increasing pointwise-intensity remappings while feeding the reconstructed grayscale images directly into downstream VLMs such as CheXzero, without modifying the backbone. Evaluated on MIMIC-CXR and transferred zero-shot to CheXpert, RSNA, ZhangLab, and VinDr-CXR using fixed source-calibrated decision thresholds, MOSS achieves a higher area under the receiver operating characteristic curve (AUC) than raw inputs on three of the four external benchmarks (RSNA, ZhangLab, and VinDr-CXR), while reducing the first-layer parameter count and multiply-accumulate operations (MACs) by $8.96\times$ and peak GPU memory footprint from $1.84\text{ GiB}$ to $0.42\text{ GiB}$ relative to reproduced NCBT. Transductive diagnostics on MIMIC-CXR to CheXpert show an $11.9\%$ reduction in proxy A-distance alongside a reconstructed-to-raw Laplacian sharpness ratio of approximately $0.46$, highlighting a clear trade-off between interface efficiency, high-frequency detail retention, and cross-domain transfer fidelity.
\end{abstract}


\section{Introduction}
\label{sec:introduction}

Chest X-ray vision-language models (VLMs) learn from large-scale collections of paired radiographs and reports, enabling zero-shot diagnosis without task-specific labels~\cite{tiu2022expert,boecking2022biovil,wang2022medclip}. However, their performance often degrades when target images diverge from the pretraining distribution. Variations in scanner hardware, acquisition protocols, and institutional preprocessing pipelines introduce photometric and structural differences that alter image appearance without reflecting underlying pathology. Furthermore, differences in patient demographics and disease prevalence across sites constitute separate sources of distribution shift~\cite{nan2022data}. Because supervised chest X-ray models are known to exploit institutional shortcut cues~\cite{zech2018variable,degrave2021ai}, VLMs pretrained on limited data sources inherit similar vulnerabilities. Improving cross-institutional generalization is therefore crucial for robust cross-domain evaluation and reliable clinical deployment.

Domain shift in medical imaging extends beyond photometric variation~\cite{nan2022data}. Whereas input-level normalization offers a direct remedy, traditional image-translation methods risk altering or hallucinating pathology-relevant structures~\cite{cohen2018distribution}. We therefore consider a canonicalization front end designed to: (i) mitigate pointwise photometric shifts without target-domain supervision, (ii) preserve local ordinal structure via intensity-order relationships, and (iii) incur minimal computational and storage overhead. Nevertheless, purely order-based front ends remain invariant only to pointwise strictly increasing components of photometric transformations, leaving spatially varying, nonmonotonic, and structural effects unaddressed.

\begin{figure*}[t]
    \centering
    \includegraphics[width=\textwidth]{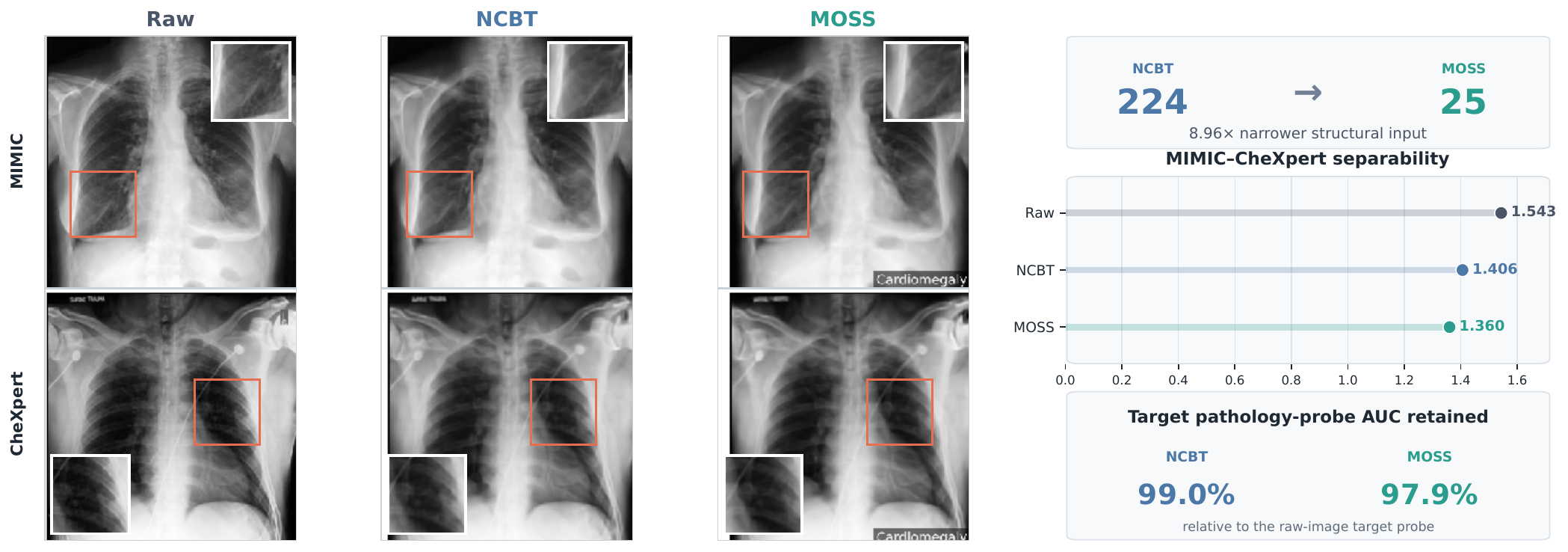}
    \caption{Overview of representation compression and cross-domain separability for MOSS relative to Raw inputs and NCBT on MIMIC and CheXpert radiographs (with zoomed regions of interest). MOSS compresses the structural input from 224 to 25 channels ($8.96\times$ narrower), lowers MIMIC--CheXpert separability from 1.543 (Raw) and 1.406 (NCBT) to 1.360, and retains 97.9\% of the raw-image target pathology-probe AUC (versus 99.0\% for NCBT).}
    \label{fig:moss_teaser}
\end{figure*}

The Neighborhood-Consistent Binary Transformation (NCBT)~\cite{liu2025ncbt} addresses the first two requirements by replacing absolute grayscale values with center-neighbor ordinal comparisons and mapping them to an intermediate-domain style. Because its output is a canonicalized radiograph, NCBT integrates upstream of existing architectures; however, adapting the downstream VLM requires retraining on canonicalized source-domain images rather than operating as a plug-and-play feature extractor. The primary drawback of NCBT, however, is its representation width: comparing each pixel against its $15^2-1$ neighbors yields 224 binary channels per pixel, significantly increasing memory, bandwidth, and first-layer computational costs (Fig.~\ref{fig:moss_teaser}). This limitation motivates our central question: \textit{Can the ordinal representation be substantially compressed while preserving exact monotone invariance and maintaining competitive cross-domain diagnostic performance?}

To answer this, we propose the Monotone-Order Structural Sketch (MOSS), a compact, fixed, nonlearned transform constructed from 32 sampled center-neighbor ordinal comparisons (eight directions across four radii). As summarized in Fig.~\ref{fig:moss_teaser}, these comparisons are consolidated via directional and radial pooling, a quadratic ordinal projection, and retained radius-1 comparison channels, yielding a streamlined 25-channel representation. The sampled ordinal comparisons---and any fixed function of their signs---are strictly invariant to pointwise strictly increasing grayscale remappings. Compared to NCBT, MOSS reduces the input channel depth of the reconstruction network from 224 to 25, achieving an $8.96\times$ reduction in first-layer convolutional parameters and multiply-accumulate (MAC) operations. A frozen reconstruction network then maps this compact representation to an intermediate chest X-ray style, feeding the canonicalized grayscale image into the downstream VLM. Following this protocol, the VLM is retrained from scratch on source-domain images generated by the corresponding frozen reconstruction network while keeping its architecture and objective unchanged.

Because reconstructing a radiograph from local ordinal relations is an ill-posed inverse problem where diverse images can share similar local orderings, we also explore a label-informed semantic variant. Here, a frozen text-conditioned medical segmentor combines the radiograph and a target pathology prompt into a spatial support mask that conditions the reconstruction network through Feature-wise Linear Modulation (FiLM)~\cite{film}. Whereas MOSS operates entirely label-free, this semantic variant incorporates ground-truth target pathology labels into the reconstruction process, serving as a label-conditioned headroom analysis to probe the limits of task-specific spatial modulation rather than an unconstrained zero-shot method.

The main contributions of this study are as follows:
\begin{itemize}
    \item We propose MOSS, a compact 25-channel ordinal representation derived from 32 sampled center-neighbor comparisons. MOSS guarantees strict invariance under pointwise strictly increasing grayscale remappings while reducing the reconstruction network's input channel depth from 224 to 25 ($8.96\times$ fewer first-layer weights and MACs than NCBT).
    \item We evaluate CheXzero retrained on MOSS-canonicalized source-domain images across four external benchmarks (CheXpert, RSNA, ZhangLab, and VinDr-CXR), benchmarking against raw and reproduced-NCBT baselines alongside thorough MOSS structural ablations.
    \item We analyze cross-domain shifts using MIMIC-CXR--CheXpert diagnostics, assess the boundaries of the monotone-invariance guarantee under controlled synthetic transformations, and examine a label-informed semantic variant as an exploratory headroom analysis.
\end{itemize}

The remainder of this paper is organized as follows. Section~\ref{sec:related} reviews related work. Section~\ref{sec:method} presents the formulation of MOSS and its invariance properties. Section~\ref{sec:experiments} details the experimental setup, representation ablations, computational efficiency analyses, label-informed comparisons, distribution-shift diagnostics, and transformation scope evaluations. Section~\ref{sec:conclusion} concludes the paper.

\section{Related Work}
\label{sec:related}

\subsection{Medical Vision-Language Models and Cross-Site Transfer}
Medical vision-language models (VLMs) learn joint representations across radiographs and clinical reports, typically via contrastive pretraining. ConVIRT~\cite{zhang2022convirt} demonstrated that paired report supervision yields robust visual encoders, while CheXzero~\cite{tiu2022expert} established that contrastively pretrained models can perform zero-shot pathology classification directly from structured prompts without task-specific fine-tuning. Subsequent architectures expanded image-text alignment through local grounding (GLoRIA~\cite{huang2021gloria}), domain-specific language modeling (BioViL~\cite{boecking2022biovil}), and semantic matching losses (MedCLIP~\cite{wang2022medclip}). However, these advances focus primarily on multi-modal alignment and do not explicitly address acquisition-induced pixel-level appearance variation.
In chest radiography, deep learning models often exploit site-specific acquisition shortcuts, leading to performance degradation on external cohorts~\cite{zech2018variable,degrave2021ai}. Because medical VLMs are pretrained on data from a limited set of institutions, their visual backbones remain susceptible to domain shifts across scanner vendors and exposure settings~\cite{nan2022data}. Our work complements VLM backbone design: rather than introducing a new multimodal architecture, MOSS canonicalizes the input radiograph before the VLM image encoder without modifying the underlying VLM architecture or loss objectives and evaluates downstream performance under strict zero-shot conditions with source-calibrated thresholds (Section~\ref{sec:harmonizer}).

\subsection{Domain Generalization and Image Harmonization}
Cross-institutional appearance variations in chest radiography originate from physical acquisition parameters (tube voltage $\mathrm{kVp}$, exposure $\mathrm{mAs}$, anti-scatter grids) that dictate image contrast and noise~\cite{Seibert2005XrayIP}, alongside proprietary post-processing look-up tables (LUTs) and windowing operations~\cite{Samei2005AssessmentOD, Manninen1992ImagePI}. Global windowing and uniform LUTs represent strictly monotonic intensity transformations (provided that saturation or clipping does not collapse intensity ranks). In contrast, scatter, Poisson noise, spatial blurring, and adaptive enhancement operate non-monotonically, thereby limiting the scope of order-based theoretical guarantees.
Domain generalization (DG) aims to train models on source domains that generalize to unseen target distributions without target-domain exposure~\cite{balaji2018metareg,li2019episodic, Zhou2021DomainGA}. In medical imaging, DG encompasses domain-invariant representation learning, meta-learning, statistical feature alignment, and style mixing~\cite{dou2019domain,zhou2021domaingeneralizationmixstyle,li2022uncertainty,chen2023treasure}. Model-level strategies like MixStyle~\cite{zhou2021domaingeneralizationmixstyle} perturb internal feature statistics. In contrast, image-level harmonization operates directly in pixel space~\cite{Yoon2023Domain, Hu2023Image}. While statistical frameworks and deep harmonization models (DeepHarmony~\cite{Dewey2019DeepHarmonyAD}, MISPEL~\cite{Torbati2023MISPELAS}) resolve inter-scanner bias, supervised variants require traveling-subject data, and unpaired GANs risk introducing hallucinated features~\cite{cohen2018distribution}. Classical preprocessing (histogram equalization, CLAHE~\cite{Reza2004RealizationOT}) lacks learned reconstruction. MOSS operates at the image level, targeting pointwise monotonic intensity transformations via a deterministic, non-learned ordinal operator coupled with a source-trained reconstruction decoder.

\subsection{Ordinal Image Representations}
Local ordinal descriptors have a rich history in computer vision, including rank and census transforms~\cite{zabih1994,demetz2015}, Local Binary Patterns (LBP)~\cite{ojala2002}, and Local Intensity Order Patterns (LIOP)~\cite{Wang2011Local}, which offer exact invariance to monotonically increasing intensity transformations. Sparse pairwise sampling schemes also underpin binary descriptors like BRIEF~\cite{calonder2010} and ORB~\cite{rublee2011} to mitigate high-frequency noise. However, classical descriptors were developed for feature matching and lack mechanisms to decode representations back into image space.
NCBT~\cite{liu2025ncbt} introduced dense center-neighbor ordinal comparisons ($224$ channels) to chest radiography, feeding an ordinal field into a decoder network that reconstructs standardized grayscale radiographs. While ordinal comparisons degrade under spatial filtering, noise, and flat low-contrast regions, MOSS maintains NCBT's exact mathematical invariance (Proposition~\ref{prop:invariance}) while compressing the dense ordinal field into a dramatically narrower $25$-channel representation ($8.96\times$ channel depth reduction) without compromising downstream cross-domain diagnostic transfer.

\subsection{Semantic Conditioning and Positioning}
Conditioning mechanisms allow auxiliary semantic or spatial information to guide reconstruction networks, such as Feature-wise Linear Modulation (FiLM)~\cite{film} or text-conditioned segmentation models like MedCLIPSeg~\cite{medclipseg}. We combine these mechanisms in an oracle variant of MOSS, where a frozen text-conditioned segmentor generates spatial support masks that modulate the reconstruction decoder via FiLM layers.
This semantic variant serves a distinct analytical purpose compared to the base MOSS pipeline. Base MOSS is trained on ChestX-ray8 without target labels or target-domain images, operating without annotations during inference. Conversely, the semantic variant conditions the segmentor using ground-truth target pathology labels for each evaluated radiograph. Consequently, its predictions represent a label-conditioned headroom analysis rather than an unconstrained zero-shot method. Furthermore, because the semantic decoder is trained on MIMIC-CXR rather than ChestX-ray8, the performance differences reflect dataset composition as well as semantic conditioning effects (Section~\ref{sec:semantic_results}).

\section{Method}
\label{sec:method}

\begin{figure*}[t]
    \centering
    \includegraphics[width=7.16in, trim={0 1cm 0 0}, clip]{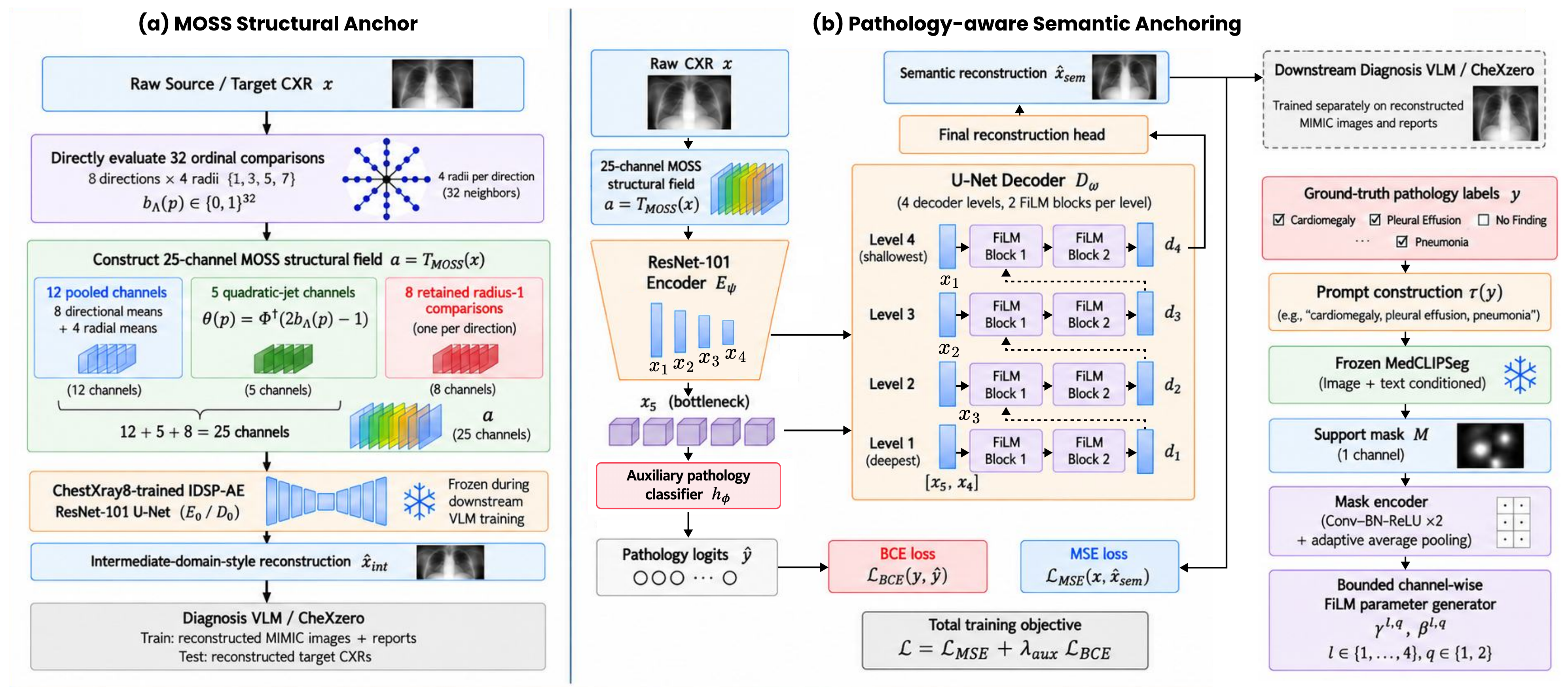}
    \caption{Overview of the MOSS framework and semantic reconstruction. (a) MOSS compresses 32 ordinal comparisons into a 25-channel structural anchor, driving canonicalized reconstruction via a decoder frozen at evaluation. (b) In the semantic variant (oracle setting), text-conditioned support masks serve as pathology-aware anchors that modulate the decoder via channel-wise FiLM and an auxiliary pathology classifier on the bottleneck. Target prompts are constructed from ground-truth pathology labels.}
    \label{fig:architecture}
\end{figure*}

We present the Monotone-Order Structural Sketch (MOSS), a fixed, non-learned canonicalization frontend designed to mitigate photometric domain shift in chest radiographs while substantially compressing ordinal representation width. MOSS guarantees exact mathematical invariance to strictly monotonic pointwise grayscale transformations applied directly at the transform input, assuming consistent reflection padding and the absence of non-monotonic quantization or clipping. An architectural overview is illustrated in Fig.~\ref{fig:architecture}. Throughout this paper, $x \in \mathbb{R}^{H \times W}$ denotes a single-channel grayscale radiograph, $\Omega = \{1,\dots,H\} \times \{1,\dots,W\}$ defines its spatial pixel domain, $p = (i,j) \in \Omega$ represents a pixel coordinate, and $\mathcal{X}$ denotes the space of input images.

The remainder of this section is organized as follows. Section~\ref{sec:prelim} reviews dense ordinal canonicalization via the Neighborhood-Consistent Binary Transformation (NCBT) and outlines its computational footprint. Section~\ref{sec:moss} formalizes the construction of MOSS and proves its exact monotone invariance. Section~\ref{sec:harmonizer} details the image reconstruction decoder and describes how canonicalized radiographs are integrated into downstream vision-language model training. Finally, Section~\ref{sec:semantic_refinement} introduces a pathology-aware semantic variant evaluated as an oracle-style headroom analysis.

\subsection{Preliminaries: Dense Ordinal Canonicalization}
\label{sec:prelim}

The Neighborhood-Consistent Binary Transformation (NCBT)~\cite{liu2025ncbt} mitigates sensitivity to photometric variations across multi-institutional chest X-ray datasets by replacing absolute pixel intensities with local center-neighbor ordinal comparisons. Because any strictly monotonic pointwise grayscale remapping preserves intensity orderings, the resulting ordinal representation is inherently invariant to contrast and illumination shifts. However, this invariance guarantee applies strictly to monotonic intensity transformations; it does not extend to spatial operations (e.g., blurring, geometric distortion, or resampling), non-monotonic intensity changes (e.g., polarity inversion), or operations that collapse distinct intensity levels (e.g., severe clipping or coarse quantization).

Formally, for an odd window size $N$, let
\begin{equation}
    \Delta_N = \left\{ (u,v) \in \mathbb{Z}^2 \setminus \{(0,0)\} : \max(|u|,|v|) \le \left\lfloor \frac{N}{2} \right\rfloor \right\},
    \label{eq:delta_n}
\end{equation}
denote the set of non-central spatial offsets within an $N \times N$ neighborhood. NCBT compares each pixel at spatial coordinate $p \in \Omega$ with every neighboring pixel at offset $\delta \in \Delta_N$, constructing a dense binary comparison tensor $B \in \{0,1\}^{H \times W \times (N^2-1)}$ defined by
\begin{equation}
    b_p(\delta) = \mathbb{I}\!\left[x(p) > x(p+\delta)\right], \qquad p \in \Omega, \; \delta \in \Delta_N,
    \label{eq:ncbt}
\end{equation}
where $\mathbb{I}[\cdot]$ denotes the indicator function. Near image boundaries, reflection padding is applied before evaluating $x(p+\delta)$ so that all padded coordinates map to valid image intensities.

\subsection{MOSS: A Compact Monotone-Order Structural Sketch}
\label{sec:moss}

MOSS is a fixed, non-learned structural summary derived from a sparse subset of the local ordinal comparisons defined in \eqref{eq:ncbt}. At each pixel, MOSS samples 32 center-neighbor comparisons from the 224 candidate pairs in the $15 \times 15$ neighborhood of the Neighborhood-Consistent Binary Transformation (NCBT). These comparisons are mapped into a compact 25-channel representation comprising 12 pooled directional/radial channels, 5 quadratic ordinal projection coefficients, and 8 fine-scale comparison channels, as formalized in \eqref{eq:moss_components}. MOSS thus operates as a compressed structural sketch of the local ordinal field rather than a lossless encoding of NCBT. Because every MOSS channel is a deterministic function of the underlying binary comparisons, the representation inherits the comparison-level invariance of NCBT: it is strictly invariant to any pointwise monotonically increasing grayscale remapping applied before the transform (Proposition~\ref{prop:invariance}).

\paragraph{Local Geometry of the Ordinal Field.}
Let $d_p(\delta) = x(p) - x(p+\delta)$ denote the intensity difference between the center pixel $p$ and its neighbor at offset $\delta = (u,v)^{\top} \in \Delta_N$, such that the corresponding NCBT comparison is $b_p(\delta) = \mathbb{I}[d_p(\delta) > 0]$. Assuming $x$ is locally twice differentiable around $p$, a second-order Taylor expansion yields
\begin{equation}
    d_p(\delta) = \boldsymbol{\alpha}_p^{\top} \boldsymbol{\phi}(\delta) + r_p(\delta), \qquad \boldsymbol{\phi}(\delta) = [\,u,\; v,\; u^2,\; uv,\; v^2\,]^{\top},
    \label{eq:taylor_local}
\end{equation}
where $\boldsymbol{\alpha}_p = -\big[\,x_u,\; x_v,\; \tfrac{1}{2}x_{uu},\; x_{uv},\; \tfrac{1}{2}x_{vv}\,\big]^{\top}$ gathers the spatial partial derivatives of $x$ at coordinate $p$, and $r_p(\delta)$ accounts for higher-order residual terms (note that $d_p(0) = 0$). Neglecting the residual $r_p$, each binary comparison approximates the sign of a quadratic polynomial in the spatial offsets:
\begin{equation}
    b_p(\delta) \approx \mathbb{I}\!\left[\boldsymbol{\alpha}_p^{\top} \boldsymbol{\phi}(\delta) > 0\right].
    \label{eq:ordinal_quadratic}
\end{equation}

Equations~(\ref{eq:taylor_local})--(\ref{eq:ordinal_quadratic}) are used strictly as conceptual motivation. Under a monotonically increasing intensity transformation $g$, the derivatives in $\boldsymbol{\alpha}_p$ scale nonlinearly via the chain rule ($g'$ and $g''$), whereas the sign of $d_p(\delta)$ remains invariant. Consequently, MOSS does not estimate continuous image derivatives $\boldsymbol{\alpha}_p$. Instead, it projectively fits the five-term quadratic basis $\boldsymbol{\phi}(\delta)$ directly onto the discrete bipolar sign patterns of the sampled comparisons, as given in \eqref{eq:ordinal_projection}. The resulting parameters form a discrete second-order \emph{ordinal jet}, namely, a polynomial summary capturing local intensity ordering. Because this functional approximation may degrade in uniform or noisy regions where intensity differences approach zero, or at larger radii where the remainder $r_p$ grows, the choice of polynomial degree is validated empirically rather than by assuming exact local quadratic behavior.

To evaluate polynomial degree selection, we benchmark polynomial bases of order $d_{\mathrm{poly}} \in \{1, \dots, 10\}$ across $15 \times 15$ local patches (100 patches per image) extracted from lung fields in 64 ChestX-ray8 radiographs~\cite{wang2017cxr8}. For each degree $d_{\mathrm{poly}}$, the basis is fitted to the 32 sampled bipolar signs via minimum-norm least squares, and the predicted sign pattern is evaluated against the full 224-comparison NCBT neighborhood (evaluating 192 unobserved out-of-sample comparisons). Evaluating out-of-sample sign fidelity is essential because nested bases inherently reduce in-sample residual error as $d_{\mathrm{poly}}$ increases. Under the 32-comparison sampling budget, sign-field agreement improves substantially from degree 1 to degree 2 (0.772 to 0.851), reaching a performance plateau across higher degrees (0.844–0.864 for $d_{\mathrm{poly}} \ge 3$). Although slightly higher out-of-sample sign agreement is achievable at $d_{\mathrm{poly}} = 6$ (0.864, a modest $+0.013$ gain requiring 27 coefficients instead of 5), $d_{\mathrm{poly}} = 2$ minimizes root-mean-square error (RMSE) while maintaining full column rank and a well-conditioned projection matrix ($\kappa = 5.0$; Section~\ref{sec:ablations} and Fig.~\ref{fig:supp_order_analysis}). This confirms that a quadratic basis ($d_{\mathrm{poly}} = 2$) provides a parsimonious trade-off among structural representation, numerical conditioning, and channel efficiency, rather than an absolute global optimum.

\paragraph{Sampled Comparison Bank and Stencil Design.}
Although the local quadratic model captures smoothly varying ordinal structure, it does not fully characterize sharp intensity boundaries, acquisition artifacts, or high-frequency noise. We therefore complement the quadratic summary with fixed directional/radial statistics and explicit fine-scale comparisons.

We define a centrally symmetric sampling stencil $\Lambda = \{\delta_m\}_{m=1}^{32} \subset \Delta_{15}$ spanning eight principal directions,
\begin{equation}
    \mathcal{D} = \{(1,0), (-1,0), (0,1), (0,-1), (1,1), (1,-1), (-1,1), (-1,-1)\},
    \label{eq:stencil_dirs}
\end{equation}
evaluated across four Chebyshev radii $\mathcal{R} = \{1, 3, 5, 7\}$, such that each offset takes the form $\delta = \varrho d$ for direction $d \in \mathcal{D}$ and radius $\varrho \in \mathcal{R}$. Because all offsets satisfy the Chebyshev norm constraint $\varrho \le 7$, the entire 32-point stencil lies strictly within the $15 \times 15$ local neighborhood. Whereas axis-aligned offsets correspond to Euclidean distances of $\varrho$ and diagonal offsets to $\varrho\sqrt{2}$ (rendering the stencil centrally symmetric rather than Euclidean-isotropic), this configuration samples the eight primary spatial rays while omitting off-ray positions (e.g., $(1,2)$) and even radii. Crucially, the stencil configuration—including its directional and radial parameters—is fixed a priori and is entirely independent of target-domain training or fine-tuning.

For a fixed ordering of the 32 offsets, the sampled comparison bank is defined as
\begin{equation}
    b_{\Lambda,m}(p) = \mathbb{I}\!\left[x(p) > x(p+\delta_m)\right], \qquad \boldsymbol{b}_{\Lambda}(p) \in \{0,1\}^{32},
    \label{eq:moss_bank}
\end{equation}
with a corresponding bipolar representation $\tilde{\boldsymbol{b}}_{\Lambda}(p) = 2\boldsymbol{b}_{\Lambda}(p) - 1 \in \{-1, +1\}^{32}$. As in \eqref{eq:ncbt}, comparisons are strictly evaluated: equal intensities yield $b_{\Lambda,m}(p) = 0$ ($\tilde{b}_{\Lambda,m}(p) = -1$). Consequently, intensity ties are not modeled as an independent state but are encoded identically to $x(p) < x(p+\delta_m)$. In flat regions or saturated plateaus where multiple neighbors tie with the center, the comparison bank collapses to an all-zero code, matching the response of a strict local minimum. Reflection padding is maintained at the image boundaries.

\paragraph{Fixed Quadratic Ordinal Projection.}
The local quadratic model in \eqref{eq:ordinal_quadratic} suggests approximating the local ordinal field within the span of the five non-constant polynomial terms up to second order. Let $\varrho_{\max} = 7$ and define the normalized spatial basis vector $\boldsymbol{\phi}(u,v) = [\,u,\; v,\; u^2,\; uv,\; v^2\,]^{\top}$, evaluated at the scaled coordinates $\delta_m / \varrho_{\max}$. Let $\Phi \in \mathbb{R}^{32 \times 5}$ denote the design matrix whose $m$-th row corresponds to $\boldsymbol{\phi}(\delta_m / \varrho_{\max})^{\top}$. Rather than solving a nonlinear threshold classification problem to recover the exact parameter vector $\boldsymbol{\alpha}_p$, we employ an efficient linear surrogate by fitting the bipolar comparison pattern $\tilde{\boldsymbol{b}}_{\Lambda}(p) \in \{-1, +1\}^{32}$ via ordinary least squares:
\begin{equation}
    \boldsymbol{\theta}(p) = \Phi^{\dagger} \tilde{\boldsymbol{b}}_{\Lambda}(p) \in \mathbb{R}^{5},
    \label{eq:ordinal_projection}
\end{equation}
where $\Phi^{\dagger} = (\Phi^{\top} \Phi)^{-1} \Phi^{\top} \in \mathbb{R}^{5 \times 32}$ represents the Moore-Penrose pseudo-inverse. For our 32-offset stencil, $\Phi$ exhibits full column rank ($\operatorname{rank}(\Phi) = 5$), which we verified both analytically and numerically. This full-rank property stems from the stencil's central symmetry: the odd columns ($u, v$) are orthogonal to the even columns ($u^2, uv, v^2$); the cross-term $uv$ is non-zero exclusively at diagonal offsets and remains orthogonal to $u^2$ and $v^2$; and $u^2$ and $v^2$ are linearly independent across axis-aligned offsets. Consequently, $\Phi^{\top} \Phi$ is strictly invertible.

Because $\Phi^{\dagger}$ is precomputed once a priori, the projection requires no per-pixel iterative optimization (such as logistic regression). Whereas least-squares fitting on $\pm 1$ bipolar signs does not guarantee exact sign-pattern recovery or precise derivative alignment with $\boldsymbol{\alpha}_p$, $\boldsymbol{\theta}(p)$ acts as a robust, low-dimensional polynomial summary of the local ordinal field. The absence of a constant term in the basis ensures that mean-comparison sign offsets are represented indirectly. At the same time, absolute local density is explicitly captured by the directional and radial pooling channels defined below. Coordinate scaling by $\varrho_{\max}$ standardizes the projection geometry, ensuring that $\boldsymbol{\theta}(p)$ is fully determined by the prescribed stencil.

\paragraph{Directional and Radial Pooling.}
To retain coarse ordinal statistics that the quadratic projection may compress, we construct fixed directional and radial pooling channels. Indexing each offset $\delta_m = \varrho_m d_m$ by direction $d_m \in \mathcal{D}$ and radius $\varrho_m \in \mathcal{R}$, we define a fixed projection matrix $\Pi \in \mathbb{R}^{12 \times 32}$ with entries
\begin{equation}
    \Pi_{k,m} = \begin{cases}
        \frac{1}{4}, & k \in \{1, \dots, 8\}, \; d_m = d^{(k)}, \\[2pt]
        \frac{1}{8}, & k = 8 + j, \; j \in \{1, \dots, 4\}, \; \varrho_m = \varrho^{(j)}, \\[2pt]
        0, & \text{otherwise},
    \end{cases}
    \label{eq:pool_matrix}
\end{equation}
where $d^{(k)}$ and $\varrho^{(j)}$ enumerate $\mathcal{D}$ and $\mathcal{R}$ in a fixed sequence. The first eight rows average sampled comparisons across the four radii within each direction, whereas the remaining four rows average comparisons across all eight directions at each respective radius. Because every row is non-negative and sums to unity, the pooled representation is given by
\begin{equation}
    \boldsymbol{\rho}(p) = \Pi \boldsymbol{b}_{\Lambda}(p) \in [0,1]^{12}.
    \label{eq:rho}
\end{equation}
Each channel represents the fraction of sampled neighbors (along a specific ray or at a given radius) that possess intensities strictly lower than the center pixel. Directional channels capture local anisotropy, whereas radial channels summarize multi-scale ordinal structure. By construction, these pooling operations are complementary and do not reconstruct the joint direction-radius distribution. Because $\boldsymbol{\rho}(p)$ is a deterministic mapping of $\boldsymbol{b}_{\Lambda}(p)$, it inherits strict invariance to monotonically increasing pointwise remappings (Proposition~\ref{prop:invariance}).

The twelve pooled channels exhibit controlled linear dependencies: because every comparison contributes to exactly one directional row (weight $\frac{1}{4}$) and one radial row (weight $\frac{1}{8}$), the following identity holds:
\begin{equation}
    \sum_{k=1}^{8} \rho_k(p) = 2 \sum_{j=1}^{4} \rho_{8+j}(p) = \frac{1}{4} \sum_{m=1}^{32} b_{\Lambda,m}(p).
    \label{eq:pool_identity}
\end{equation}
This structural constraint implies $\operatorname{rank}(\Pi) \le 11$ (confirmed numerically). When combined with additional identities that link radial pooling to fine-scale comparison subsets, the full 25-channel MOSS representation spans at most 23 linear dimensions. This intentional redundancy is designed to structure the feature space for downstream convolutional encoding rather than enforce minimal-rank compression.

\paragraph{Fine-Scale Comparison Channels.}
Finally, we explicitly retain the eight radius-1 comparisons to preserve local order information that may otherwise be attenuated by spatial pooling or low-dimensional polynomial projection. Let $R_{\mathrm{sel}} \in \{0,1\}^{8 \times 32}$ be the fixed binary selection matrix extracting the eight radius-1 comparisons (one per direction in $\mathcal{D}$, ordered as specified in the Supplementary Material). We define
\begin{equation}
    \boldsymbol{\eta}(p) = R_{\mathrm{sel}} \boldsymbol{b}_{\Lambda}(p) \in \{0,1\}^{8}.
    \label{eq:eta}
\end{equation}
We refer to $\boldsymbol{\eta}(p)$ as the fine-scale comparison channels because they represent a selected subset of the raw comparisons rather than a residual derived from a prediction error. Because $\boldsymbol{\eta}(p)$ is a subset of $\boldsymbol{b}_{\Lambda}(p)$, it introduces no independent information relative to the other feature groups; rather, it makes local radius-1 bits directly accessible to the reconstruction network instead of leaving them mixed into $\boldsymbol{\rho}(p)$ and $\boldsymbol{\theta}(p)$.

\paragraph{Complete MOSS Representation.}
The three fixed feature groups are concatenated to form the complete MOSS representation:
\begin{equation}
    \mathcal{T}_{\mathrm{MOSS}}(x)(p) = \left[\, \boldsymbol{\rho}(p)^{\top},\; \boldsymbol{\theta}(p)^{\top},\; \boldsymbol{\eta}(p)^{\top} \,\right]^{\top} \in \mathbb{R}^{25}.
    \label{eq:moss_components}
\end{equation}
These three groups provide complementary structural summaries of the sampled ordinal field: $\boldsymbol{\rho}(p)$ captures coarse directional and radial organization, $\boldsymbol{\theta}(p)$ provides a low-order polynomial fit to the bipolar comparison patterns, and $\boldsymbol{\eta}(p)$ preserves explicit radius-1 pairwise orderings. All 25 channels are deterministic functions of the underlying 32 binary comparisons, rendering the representation intentionally redundant. Consequently, MOSS is not a lossless encoding of the 32-bit sample bank nor of the dense 224-comparison NCBT field; rather, it is a structured, lower-width summary designed to compress channel capacity. The groups also span distinct value domains: $\boldsymbol{\rho}(p) \in [0,1]^{12}$ consists of averaged fractional counts, $\boldsymbol{\eta}(p) \in \{0,1\}^{8}$ is binary, and $\boldsymbol{\theta}(p) \in \mathbb{R}^{5}$ is real-valued with bounded magnitude given its definition as a linear projection of $\tilde{\boldsymbol{b}}_{\Lambda}(p) \in \{-1, +1\}^{32}$.

Whereas the underlying 32-bit sample bank can be bit-packed for disk storage ($0.25\text{ MiB}$ per $256 \times 256$ image), materializing the full 25-channel MOSS representation as a Float32 tensor for neural network ingestion requires $6.25\text{ MiB}$ because its real-valued projection and pooling channels preclude bit-level packing. MOSS contains no trainable parameters, and its construction is entirely independent of target-domain data. The sole learned component in the pipeline is the subsequent reconstruction network described in Section~\ref{sec:harmonizer}. The invariance of MOSS to strictly increasing pointwise grayscale remappings is a direct consequence of the fixed comparison construction itself (Proposition~\ref{prop:invariance}), rather than an empirical property achieved through learning.

\begin{proposition}[Exact Invariance to Strictly Increasing Pointwise Remappings at the Immediate Input]
\label{prop:invariance}
    Let $x \in \mathbb{R}^{H \times W}$ denote an exact real-valued input tensor at the immediate boundary of $\mathcal{T}_{\mathrm{MOSS}}$, and let $g: \mathbb{R} \to \mathbb{R}$ be a strictly increasing function applied pointwise, such that $(g \circ x)(p) = g(x(p))$. Assume that: (i) the same reflection-padding rule is used to evaluate $\mathcal{T}_{\mathrm{MOSS}}(x)$ and $\mathcal{T}_{\mathrm{MOSS}}(g \circ x)$, and (ii) $g \circ x$ is represented as an exact real value during evaluation, without intervening finite-precision quantization, clipping, or pre-transform spatial resizing. Then, $\mathcal{T}_{\mathrm{MOSS}}(g \circ x)(p) = \mathcal{T}_{\mathrm{MOSS}}(x)(p)$ for every $p \in \Omega$.
\end{proposition}

\begin{proof}
    Reflection padding is defined by a coordinate index mapping $\pi: \mathbb{Z}^2 \to \Omega$ independent of pixel intensities, yielding padded values $\bar{x}(q) = x(\pi(q))$. Because padding strictly copies existing image values, the padded extension of $g \circ x$ is given by $g \circ \bar{x}$.

    Fix $p \in \Omega$ and $m \in \{1, \dots, 32\}$. Both $\bar{x}(p) = x(p)$ and $\bar{x}(p+\delta_m)$ correspond to valid image coordinates. Because $g$ is strictly increasing, $a > b \iff g(a) > g(b)$ for all real $a, b$, which implies
    \begin{equation}
        x(p) > \bar{x}(p+\delta_m) \iff g(x(p)) > g(\bar{x}(p+\delta_m)).
        \label{eq:strict_order_equiv}
    \end{equation}
    The strict comparison depends entirely on this inequality, so ties and ``smaller than'' outcomes follow the identical equivalence. Consequently, $b_{\Lambda,m}^{g \circ x}(p) = b_{\Lambda,m}^{x}(p)$ for all $m$ and $p$, yielding $\tilde{\boldsymbol{b}}_{\Lambda}^{g \circ x}(p) = \tilde{\boldsymbol{b}}_{\Lambda}^{x}(p)$.

    Each MOSS channel group applies image-independent linear or affine mappings to these comparison vectors: $\boldsymbol{\rho} = \Pi \boldsymbol{b}_{\Lambda}$ and $\boldsymbol{\eta} = R_{\mathrm{sel}} \boldsymbol{b}_{\Lambda}$ are linear in $\boldsymbol{b}_{\Lambda}$, whereas $\boldsymbol{\theta} = \Phi^{\dagger} \tilde{\boldsymbol{b}}_{\Lambda}$ is linear in $\tilde{\boldsymbol{b}}_{\Lambda}$ and affine in $\boldsymbol{b}_{\Lambda}$. Because $\boldsymbol{b}_{\Lambda}$ and $\tilde{\boldsymbol{b}}_{\Lambda}$ remain invariant, $\boldsymbol{\rho}(p)$, $\boldsymbol{\theta}(p)$, and $\boldsymbol{\eta}(p)$ are likewise unchanged. Thus, $\mathcal{T}_{\mathrm{MOSS}}(g \circ x)(p) = \mathcal{T}_{\mathrm{MOSS}}(x)(p)$ for every $p \in \Omega$.
\end{proof}

The scope of Proposition~\ref{prop:invariance} is strictly limited to strictly increasing pointwise remappings applied immediately preceding $\mathcal{T}_{\mathrm{MOSS}}$, using a uniform transformation $g$ across all pixels. Boundary padding selection is critical: reflection padding preserves comparison orderings because padded values are direct copies of image pixels, whereas constant padding introduces external values that can alter neighborhood comparisons unless the constant itself transforms under $g$. Subsequent quantization or finite-precision arithmetic can map distinct intensities to identical discrete levels, introducing artificial ties and modifying the comparison field; thus, invariance is exact for idealized real-valued transforms and holds up to floating-point rounding in practice.

Furthermore, this guarantee does not extend to non-strictly increasing operations (e.g., intensity clipping, which is monotone non-decreasing but collapses distinct intensities at saturation bounds), decreasing transformations (e.g., polarity inversion, which reverses comparison outcomes), spatially varying remappings $g_p$ (e.g., local bias fields or vignetting), spatial transformations (e.g., blurring, resampling, or geometric deformation), or additive noise. Preprocessing operations applied after $g$ and before $\mathcal{T}_{\mathrm{MOSS}}$ generally do not commute with $g$, meaning that the theoretical invariance applies strictly to the tensor entering $\mathcal{T}_{\mathrm{MOSS}}$.

\paragraph{Computational Complexity.}
Consider a first convolutional layer with a kernel size of $K_h \times K_w$, $C_{\mathrm{in}}$ input channels, and $C_{\mathrm{out}}$ output channels. The parameter weight count is given by
\begin{equation}
    P_1 = K_h K_w C_{\mathrm{in}} C_{\mathrm{out}},
    \label{eq:p1}
\end{equation}
excluding $C_{\mathrm{out}}$ bias parameters. For an output feature map of spatial size $H_{\mathrm{out}} \times W_{\mathrm{out}}$, the number of multiply-accumulate (MAC) operations is
\begin{equation}
    \mathrm{MACs}_1 = K_h K_w C_{\mathrm{in}} C_{\mathrm{out}} H_{\mathrm{out}} W_{\mathrm{out}}.
    \label{eq:macs1}
\end{equation}
For fixed kernel dimensions, output channels, and spatial resolution, both the weight count (exclusive of biases) and MAC operations scale linearly with input channel depth $C_{\mathrm{in}}$. Because bias parameters are independent of $C_{\mathrm{in}}$, the total parameter footprint scales affinely rather than strictly linearly.

Replacing the 224-channel Neighborhood-Consistent Binary Transformation (NCBT) representation with the 25-channel MOSS input reduces the weight count and MAC operations of the first convolutional layer by a factor of $224 / 25 = 8.96\times$. Equivalently, MOSS incurs approximately $11.2\%$ of NCBT's first-layer computational overhead, representing an $88.8\%$ reduction. Under identical spatial dimensions and numerical precision, the materialized Float32 input tensor size scales proportionally with channel depth $H W C_{\mathrm{in}}$. Note, however, that. In contrast, NCBT channels are strictly binary and amenable to bit-packing for disk storage ($1.75\text{ MiB}$ per image), the real-valued pooling and projection channels ($\boldsymbol{\rho}$ and $\boldsymbol{\theta}$) in MOSS preclude identical bit-level tensor packing, requiring $6.25\text{ MiB}$ when materialized as Float32 tensors (though the underlying 32-bit comparison bank can be separately stored as a $0.25\text{ MiB}$ packed payload).

The vast majority of this computational reduction stems from sparse sampling rather than the feature mapping itself: out of the 199 channels removed relative to NCBT, 192 are eliminated by restricting the stencil to 32 sampled comparisons, whereas only 7 are removed by projecting those 32 comparisons into the 25-channel MOSS format. A baseline model operating directly on the raw 32-channel sampled bank $\boldsymbol{b}_{\Lambda}$ achieves an identical first-layer cost ratio of $224/32 = 7.0\times$ compared to NCBT. Because every MOSS channel is a linear or affine function of $\boldsymbol{b}_{\Lambda}$, the subsequent projection reduces first-layer cost by a modest factor of $32 / 25 = 1.28\times$ without introducing independent information. We empirically compare MOSS against the raw 32-channel bank in Section~\ref{sec:ablations} to evaluate the utility of the transform beyond spatial sampling. Crucially, these figures reflect the analytic complexity of the first convolutional layer alone and do not imply an $8.96\times$ end-to-end runtime speedup. Total execution latency is influenced by auxiliary computational costs—including generating the MOSS representation, executing deeper network layers, memory access overhead, and hardware-specific implementations. Analytic first-layer costs and measured empirical runtimes are detailed separately in Section~\ref{sec:efficiency}.

\subsection{Reconstruction Network and VLM Interface}
\label{sec:harmonizer}

To map the 25-channel MOSS representation back to an image space, we adopt the Intermediate Domain Style-Preserving Autoencoder (IDSP-AE) architecture~\cite{liu2025ncbt}, instantiated as a ResNet-101 U-Net (Section~\ref{sec:experimental_setup}). The reconstruction network $\mathcal{H}_{0}$ maps the 25-channel tensor $\boldsymbol{a} = \mathcal{T}_{\mathrm{MOSS}}(x) \in \mathbb{R}^{H \times W \times 25}$ to a single-channel reconstructed radiograph $\hat{x} \in \mathbb{R}^{H \times W}$:
\begin{equation}
    \hat{x} = \mathcal{H}_{0}(\boldsymbol{a}),
    \label{eq:base_harmonizer}
\end{equation}
where $\mathcal{H}_{0}$ consists of an encoder $E_{0}$ and a decoder $D_{0}$ coupled via skip connections. The network is trained to reconstruct the original image using a pixel-wise mean squared error (MSE) loss:
\begin{equation}
    \mathcal{L}_{\mathrm{MSE}} = \frac{1}{HW} \sum_{i=1}^{H} \sum_{j=1}^{W} \bigl(\hat{x}(i,j) - x(i,j)\bigr)^{2}.
    \label{eq:mse}
\end{equation}

Because $\mathcal{H}_{0}$ is trained exclusively on the NIH ChestX-ray8 dataset~\cite{wang2017cxr8} using only ordinal input features without an explicit style-normalization loss, the reconstructions naturally reflect the appearance statistics of the training domain. Accordingly, we adopt ``canonicalization'' as the term for this transformation pipeline. Following training for a fixed number of epochs (Section~\ref{sec:experimental_setup}), $\mathcal{H}_{0}$ is frozen in its entirety and remains untouched during target-domain evaluation. All downstream images from MIMIC-CXR~\cite{johnson2019mimic} and target benchmarks are processed through this frozen network.

To evaluate the representation impact, CheXzero~\cite{tiu2022expert} is retrained from scratch on MIMIC-CXR images processed by the frozen reconstruction pipeline. Separate CheXzero models are trained for each input representation (raw images, NCBT, MOSS, and the semantic variant) under identical optimization protocols (Section~\ref{sec:experimental_setup}); the baseline raw model is trained on unprocessed MIMIC-CXR images. The single-channel output $\hat{x}$ is replicated across three channels to match the input specifications of the CheXzero image encoder, with standard CheXzero resolution and intensity normalization applied. Whereas this pipeline preserves CheXzero's core architecture, objective function, and prompt templates without modification, it requires retraining the downstream VLM for each input representation from scratch, precluding plug-and-play evaluation on fixed pretrained checkpoints. Pipeline overhead consists of computing $\mathcal{T}_{\mathrm{MOSS}}$ followed by a single forward pass of $\mathcal{H}_{0}$ per image.

During evaluation, $\mathcal{H}_{0}$ operates as a deterministic mapping. Consequently, wherever Proposition~\ref{prop:invariance} holds at the input of $\mathcal{T}_{\mathrm{MOSS}}$, the composite transformation $\mathcal{H}_{0} \circ \mathcal{T}_{\mathrm{MOSS}}$ yields identical reconstructions $\hat{x}$ for both $x$ and $g \circ x$, subject to floating-point numerical precision limits. Because real-world photometric variations typically occur earlier in the image acquisition pipeline and are followed by non-commuting operations (e.g., spatial resampling, filtering, or quantization), this exact theoretical invariance does not automatically extend to clinical deployment data. To address this distinction, we (i) empirically verify exact invariance under controlled synthetic remappings applied directly at the immediate input of $\mathcal{T}_{\mathrm{MOSS}}$, (ii) evaluate quantitative zero-shot cross-site transfer performance across four diverse clinical cohorts in Section~\ref{sec:experiments}, and (iii) perform a qualitative failure-mode and stress-test analysis under non-monotonic spatial and photometric degradations in Section~\ref{sec:scope}.

\subsection{Label-Informed Semantic Variant}
\label{sec:semantic_refinement}

The Monotone-Order Structural Sketch (MOSS) representation, denoted as $\boldsymbol{a} = \mathcal{T}_{\mathrm{MOSS}}(x)$ for an input image $x \in \mathcal{X}$ (where $\mathcal{X}$ represents the image space), is computed exclusively from sampled order relations and thus does not uniquely determine absolute pixel intensities. For a tolerance $\varepsilon \ge 0$, the set of images consistent with $\boldsymbol{a}$ is defined as
\begin{equation}
    \mathcal{Z}_{\varepsilon}(\boldsymbol{a}) =
    \left\{\bar{x} \in \mathcal{X} :
    \bigl\|\mathcal{T}_{\mathrm{MOSS}}(\bar{x}) - \boldsymbol{a}\bigr\|_{2} \le \varepsilon\right\},
    \label{eq:inverse_set}
\end{equation}
where $\|\cdot\|_{2}$ aggregates errors over all pixels and channels. Even for $\varepsilon = 0$, this set contains $g \circ x$ for any strictly increasing intensity transformation $g$ (Proposition~\ref{prop:invariance}), reflecting an intrinsic ambiguity of order-based representations that similarly affects methods such as the Neighborhood-Consistent Binary Transformation (NCBT).

To investigate whether label-conditioned context mitigates this ambiguity and impacts downstream performance, we construct a label-informed headroom variant. This model employs an encoder–decoder architecture (instantiated with a ResNet-101 encoder $E_{\psi}$ and a U-Net decoder $D_{\omega}$) integrated with Feature-wise Linear Modulation (FiLM)~\cite{film}. Whereas the generative components are trained on MIMIC-CXR, the underlying text-conditioned segmentor remains frozen. Because this variant incorporates ground-truth target-label supervision and differs in its training-data distribution from the base MOSS pipeline, its predictions are neither zero-shot nor deployable. It serves as an exploratory headroom analysis of label-conditioned reconstruction rather than a strict mathematical upper bound or an isolated assessment of conditioning alone.

\paragraph{Label-Derived Conditioning Vector.}
To guide the reconstruction with semantic priors, we construct a compact conditioning vector from the multi-label pathology vector $\boldsymbol{y} \in \{0,1\}^{K}$, where $K$ denotes the total number of evaluated pathology classes. Active labels are mapped to a textual prompt $\tau(\boldsymbol{y})$ using a predefined template. Let $\mathcal{S}$ denote a frozen text-conditioned segmentor (such as MedCLIPSeg~\cite{medclipseg}) that processes the raw radiograph $x$ alongside $\tau(\boldsymbol{y})$ to yield a semantic segmentation map. This map is then processed by a lightweight convolutional head $f_{\mathrm{mask}}$ and a spatial pooling operator $\operatorname{Pool}$ to form the conditioning vector
\begin{equation}
    \boldsymbol{s} = \operatorname{Pool}\!\Bigl(f_{\mathrm{mask}}\bigl(\mathcal{S}(x, \tau(\boldsymbol{y}))\bigr)\Bigr),
    \label{eq:semantic_anchor}
\end{equation}
which captures the coarse spatial layout of the semantic features to parameterize the Feature-wise Linear Modulation (FiLM) layers in the decoder.

\paragraph{FiLM Conditioning.}
To integrate semantic guidance into the generation process, we employ FiLM~\cite{film} across the decoder hierarchy. Specifically, the semantic vector $\boldsymbol{s}$ is mapped to per-channel scale ($\boldsymbol{\gamma}$) and shift ($\boldsymbol{\beta}$) parameters for each decoder level, which modulate the intermediate feature maps via bounded affine transformations to ensure training stability. Denoting the encoder bottleneck and skip connections by $(\boldsymbol{z}, \{u_k\}) = E_{\psi}(\boldsymbol{a})$, the semantic reconstruction is produced by the conditioned decoder $D_{\omega}$ as
\begin{equation}
    \hat{x}_{\mathrm{sem}} = D_{\omega}\!\Bigl(\boldsymbol{z}, \{u_k\}; \{\boldsymbol{\gamma}, \boldsymbol{\beta}\}\Bigr).
    \label{eq:semantic_reconstruction}
\end{equation}

\paragraph{Auxiliary Supervision.}
To encourage the bottleneck representation $\boldsymbol{z}$ to retain pathology-discriminative features, an auxiliary multi-label classifier $h_{\xi}$ predicts pathology logits $\hat{\boldsymbol{y}} = h_{\xi}(\boldsymbol{z}) \in \mathbb{R}^{K}$ from the bottleneck features passed to the decoder. The composite objective function is given by
\begin{equation}
    \mathcal{L} = \mathcal{L}_{\mathrm{MSE}}(\hat{x}_{\mathrm{sem}}, x) + \lambda_{\mathrm{aux}} \mathcal{L}_{\mathrm{BCE}}(\boldsymbol{y}, \hat{\boldsymbol{y}}),
    \label{eq:total_loss}
\end{equation}
where $\mathcal{L}_{\mathrm{MSE}}$ is defined in \eqref{eq:mse}, evaluated at $\hat{x} = \hat{x}_{\mathrm{sem}}$, and $\mathcal{L}_{\mathrm{BCE}}$ denotes the multi-label binary cross-entropy loss over $K$ pathology classes:
\begin{equation}
    \mathcal{L}_{\mathrm{BCE}}(\boldsymbol{y}, \hat{\boldsymbol{y}}) = -\frac{1}{K}\sum_{k=1}^{K}\Bigl[y_k\log\sigma(\hat{y}_k) + (1-y_k)\log\bigl(1-\sigma(\hat{y}_k)\bigr)\Bigr],
    \label{eq:bce_loss}
\end{equation}
where $\sigma(\cdot)$ represents the standard logistic sigmoid function, and $\lambda_{\mathrm{aux}}$ controls the weighting of the auxiliary regularization loss. During training on MIMIC-CXR, $\boldsymbol{y}$ corresponds to the source multi-label target vector. The auxiliary classification head $h_{\xi}$ is active exclusively during training and is discarded before downstream evaluation.

Consequently, this semantic variant is supervised by pathology labels through both the classification objective $\mathcal{L}_{\mathrm{BCE}}$ and the label-derived prompt $\tau(\boldsymbol{y})$ used for spatial modulation. At inference, $\tau(\boldsymbol{y})$ is constructed using the ground-truth multi-label vector of each evaluated target image and passed to MedCLIPSeg~\cite{medclipseg}, which subsequently modulates the decoder via FiLM layers. Ground-truth target labels are thus provided as direct input during image canonicalization. Because the downstream classification area under the receiver operating characteristic curve (AUC) is evaluated against the identical target labels used to build $\tau(\boldsymbol{y})$, performance gains from this variant represent an exploratory headroom analysis probing the impact of spatial conditioning, rather than an estimate of zero-shot performance on unannotated target images.

\section{Experiments and Results}
\label{sec:experiments}

We evaluate whether MOSS achieves cross-domain diagnostic transfer that is competitive with dense ordinal canonicalization (NCBT) and raw inputs, while substantially reducing the reconstruction network's input interface depth. The experimental protocol is detailed in Section~\ref{sec:experimental_setup}. Main cross-domain diagnostic results across external benchmarks are presented in Section~\ref{sec:main_results}, followed by an analysis of computational efficiency, parameter reduction, and runtime in Section~\ref{sec:efficiency}. Section~\ref{sec:ablations} evaluates representation design choices, including polynomial degree selection and raw comparison baselines. Section~\ref{sec:semantic_results} examines the label-informed semantic variant, Section~\ref{sec:shift} presents domain-shift diagnostics, Section~\ref{sec:scope} investigates the operational scope and failure modes of the monotone-invariance guarantee, and Section~\ref{sec:limitations} discusses study limitations.

\subsection{Experimental Setup}
\label{sec:experimental_setup}

\paragraph{Datasets and Cohorts.}
The Neighborhood-Consistent Binary Transformation (NCBT) and MOSS reconstruction networks are trained unsupervised on the NIH ChestX-ray8 dataset~\cite{wang2017cxr8}, thereby establishing the canonicalization domain. Downstream CheXzero models are trained on $377{,}110$ MIMIC-CXR image–report pairs~\cite{johnson2019mimic,tiu2022expert}, using a patient-level held-out split for hyperparameter tuning. Transfer performance is evaluated across four external target benchmarks representing diverse clinical environments: CheXpert~\cite{irvin2019chexpert}, RSNA Pneumonia~\cite{shih2019rsna}, the pediatric cohort of Kermany et al.~\cite{kermany2018identifying} (ZhangLab), and VinDr-CXR~\cite{nguyen2022vindr}. Notably, ZhangLab introduces substantial shifts in anatomy and age distribution, as well as acquisition variation. Neither target-domain images nor target labels are accessed during reconstruction network training. In contrast, the label-informed semantic variant is trained on MIMIC-CXR and incorporates target-level prompt conditioning at evaluation time (Section~\ref{sec:semantic_refinement}). Table~\ref{tab:datasets} details dataset splits, sample sizes, and evaluated pathology classes.

\paragraph{Preprocessing and Image Dimensions.}
Raw radiographs across all datasets (originating from DICOM, PNG, or JPEG sources) are standardized to a resolution of $256 \times 256$ pixels using bicubic interpolation. Pixel intensities are rescaled to $[0,1]$ via min–max normalization before evaluating $\mathcal{T}_{\mathrm{MOSS}}$ or NCBT. Consequently, the monotone-invariance guarantee established in Proposition~\ref{prop:invariance} applies strictly to the normalized tensor entering the transformation at this standardized $256 \times 256$ resolution, noting that bicubic resizing and finite-precision quantization can introduce minor deviations in practice.

\paragraph{Label Mapping and Uncertainty Handling.}
Following standard CheXzero evaluation protocols, uncertain annotations in multi-label targets (e.g., CheXpert's ``unsure'' labels $u=-1$) are mapped to $0$ (treated as negative). Binary ground-truth labels are directly aligned with the target pathology definitions specified for each benchmark.

\paragraph{Evaluated Representations and Training Protocol.}
We evaluate four input configurations: (i) \emph{raw} radiographs, (ii) \emph{NCBT} (dense 224-channel baseline), (iii) \emph{MOSS} (25-channel structural sketch), and (iv) the \emph{label-informed semantic variant}. Hyperparameters for the canonicalization networks are summarized in Table~\ref{tab:supp_training_settings}. The MOSS reconstruction model shares the ResNet-101 U-Net architecture of the reproduced NCBT baseline, differing only in first-layer channel depth (25 vs. 224 channels). Both networks are trained on ChestX-ray8 for 30 epochs using the Adam optimizer with a batch size of 128 and an initial learning rate of $10^{-4}$. Once trained, the reconstruction models are frozen and applied to MIMIC-CXR and all target evaluation sets without further adaptation. For each input representation, an independent CheXzero model is trained from scratch on MIMIC-CXR image–report pairs using identical optimization settings, and the checkpoint that achieves the highest macro-AUC on the MIMIC-CXR validation split is selected. All hardware benchmarks are measured on a single NVIDIA A100 GPU (80 GB) using PyTorch 2.1 under CUDA 12.1, processing single-channel radiographs at a standardized spatial resolution of $256 \times 256$ pixels.

\paragraph{Zero-Shot Inference and Prompt Ensembling.}
Zero-shot classification adheres to the standard CheXzero framework. For each target finding, image embeddings are compared against text embeddings synthesized from an ensemble of three descriptive prompt templates (e.g., \textit{``Findings are consistent with \{finding\}.''}, \textit{``A chest radiograph demonstrating \{finding\}.''}, and \textit{``Radiograph shows evidence of \{finding\}.''}). Class probabilities are computed as the average cosine similarity across the prompt ensemble.

\paragraph{Evaluation Metrics and Cross-Dataset Averaging.}
For a target benchmark with $C$ pathology findings, the per-class area under the receiver operating characteristic curve ($\mathrm{AUC}_c$) is evaluated independently for each class against binary ground-truth labels. Dataset-level macro-AUC is defined as the unweighted arithmetic mean:
\begin{equation}
    \mathrm{AUC}_{\mathrm{macro}} = \frac{1}{C} \sum_{c=1}^{C} \mathrm{AUC}_c.
    \label{eq:macro_auc}
\end{equation}
Unobserved findings within a dataset are excluded from class-level evaluations. To summarize overall cross-domain transfer performance across the four external cohorts, we report per-dataset macro-AUCs alongside an unweighted overall mean, $(\mathrm{AUC}_{\mathrm{CheXpert}} + \mathrm{AUC}_{\mathrm{RSNA}} + \mathrm{AUC}_{\mathrm{ZhangLab}} + \mathrm{AUC}_{\mathrm{VinDr-CXR}}) / 4$. Because target benchmarks address distinct clinical tasks and disease prevalences ($C=5$ for CheXpert, $C=1$ for RSNA, $C=1$ for ZhangLab, and $C=6$ for VinDr-CXR), this cross-dataset average serves strictly as a descriptive summary metric rather than a population-weighted inference estimate.

\paragraph{Decision Thresholds and Evaluation Metrics.}
Primary zero-shot classification quality across target benchmarks is measured by the area under the receiver operating characteristic curve (AUC), which provides a threshold-independent assessment of ranking fidelity. To evaluate threshold-dependent metrics (accuracy and macro-$F_1$ score) under a strict zero-shot protocol, decision thresholds are calibrated exclusively on the MIMIC-CXR validation set by maximizing the $F_1$ score for each pathology. These source-calibrated thresholds are subsequently applied without modification or target-level tuning across all four external target datasets (CheXpert, RSNA, ZhangLab, and VinDr-CXR). This guarantees that no target-domain labels or target validation splits are accessed during evaluation, preserving strict zero-shot conditions across all threshold-dependent metrics.

\begin{table*}[t]
\centering
\caption{Overview of Evaluation Datasets, Task Specifications, and Sample Counts. Summary of external target benchmarks used to evaluate cross-domain transfer performance, including evaluated pathology findings and test split sizes.}
\label{tab:datasets}
\footnotesize
\setlength{\tabcolsep}{4pt}
    \begin{tabular}{llrl}
        \hline
        Dataset & Target Domain / Cohort & Sample Count & Evaluated Findings / Target Classes \\
        \hline
        CheXpert~\cite{irvin2019chexpert} & Multi-institution adult (USA) & 500 test images & Atelectasis, Cardiomegaly, Consolidation, Edema, Pleural Effusion \\
        RSNA Pneumonia~\cite{shih2019rsna} & Multi-center pneumonia screening & 3{,}000 test images & Lung Opacity / Pneumonia \\
        ZhangLab~\cite{kermany2018identifying} & Pediatric chest radiography & 624 test images & Normal vs. Pneumonia (Bacterial / Viral) \\
        VinDr-CXR~\cite{nguyen2022vindr} & Multi-vendor Vietnamese hospitals & 3{,}000 test images & 6 Common Thoracic Pathologies \\
        \hline
    \end{tabular}
\end{table*}

\begin{table}[t]
\centering
\caption{Reconstruction Network Architecture and Training Hyperparameters. Optimization settings and structural parameters for the canonicalization models. The external frozen segmentor (MedCLIPSeg) is strictly required only by the pathology-aware semantic anchoring pathway.}
\label{tab:supp_training_settings}
\footnotesize
\setlength{\tabcolsep}{2.5pt}
\renewcommand{\arraystretch}{1.12}
\begin{tabular}{@{}p{0.30\columnwidth}p{0.33\columnwidth}p{0.33\columnwidth}@{}}
    \hline
    Component & Base MOSS Reconstruction & Pathology-Aware Semantic Anchoring \\
    \hline
    Training images & ChestX-ray8 & MIMIC-CXR \\
    Structural input & 25-channel MOSS & 25-channel MOSS \\
    Backbone & ResNet-101 U-Net & ResNet-101 U-Net with FiLM \\
    Epochs & 30 & 30 \\
    Global batch size & 128 & 128 \\
    Optimizer & Adam & Adam \\
    Initial learning rate & $10^{-4}$ & $10^{-4}$ \\
    Auxiliary-loss weight ($\lambda_{\mathrm{aux}}$) & -- & $0.025$ \\
    Frozen external model & None & MedCLIPSeg~\cite{medclipseg} \\
    \hline
\end{tabular}
\end{table}

\subsection{Cross-Domain Diagnostic Performance}
\label{sec:main_results}

Table~\ref{tab:main_results} presents cross-domain transfer performance across the four external target datasets. We compare the three label-free input representations: raw radiographs, reproduced Neighborhood-Consistent Binary Transformation (NCBT), and MOSS (the label-informed semantic variant is analyzed separately in Section~\ref{sec:semantic_refinement}). Because all evaluations reflect a single experimental run, minor performance variations ($\le 1.0\%$) are treated as directional observations rather than statistically significant gains. All quantitative results reflect a strict zero-shot transfer setup: models trained on MIMIC-CXR are evaluated on external target cohorts without exposure to target images or labels during training, hyperparameter tuning, or decision threshold selection. In contrast to exploratory target-calibrated operating points, all reported accuracy and $F_1$ scores are computed using fixed, source-calibrated decision thresholds derived exclusively by maximizing the $F_1$ score on the MIMIC-CXR validation split (Section~\ref{sec:experimental_setup}).

\paragraph{MOSS vs.\ Raw CheXzero.}
MOSS achieves higher zero-shot AUCs than raw CheXzero on RSNA ($+0.39\%$), ZhangLab ($+6.61\%$), and VinDr-CXR ($+0.51\%$), whereas it exhibits a slight reduction on CheXpert ($-1.01\%$). The gains on RSNA and VinDr-CXR are modest, whereas the substantial increase on ZhangLab highlights performance on a pediatric cohort where anatomical, age, and acquisition shifts coincide. Regarding threshold-dependent metrics (accuracy and $F_1$), decision thresholds calibrated on the MIMIC-CXR validation split ensure that no target-domain labels are exposed across all four benchmarks, thereby making all operational metrics representative of true zero-shot transfer. On CheXpert, MOSS lowers accuracy by $5.80\%$ and $F_1$ by $4.90\%$ compared with raw CheXzero, with accuracy falling $5.08\%$ below the reproduced NCBT ($71.32\%$ vs.\ $76.40\%$). These thresholded drops exceed the corresponding AUC variations, suggesting that input canonicalization slightly alters downstream prediction calibration relative to source-calibrated operating points.

\paragraph{MOSS vs.\ Reproduced NCBT.}
Compared with the reproduced NCBT, MOSS demonstrates a higher AUC on RSNA ($+1.06\%$) and ZhangLab ($+2.04\%$), whereas it performs worse on CheXpert ($-0.37\%$) and VinDr-CXR ($-1.95\%$). Across all four target benchmarks, the descriptive unweighted macro-average AUC is $88.12\%$ for raw CheXzero, $89.55\%$ for reproduced NCBT, and $89.74\%$ for MOSS. Excluding the pediatric ZhangLab dataset yields a three-dataset macro-average AUC of $88.49\%$ for raw, $88.87\%$ for NCBT, and $88.45\%$ for MOSS. Despite reducing the input channel depth by $8.96\times$, MOSS maintains competitive overall transfer performance compared with dense NCBT. The AUC trade-off observed on VinDr-CXR ($79.92\%$ vs.\ $81.87\%$) suggests that sparse stencil sampling may omit fine local textural cues that are beneficial for certain complex multi-label tasks.

\paragraph{Comparison with Published NCBT Baselines.}
Our reproduced NCBT baseline deviates from previously published results, most notably on VinDr-CXR ($81.87\%$ vs.\ $71.40\%$) and ZhangLab ($91.57\%$ vs.\ $95.00\%$). These differences correspond to variations in implementation protocols, including exact evaluation splits, prompt-ensembling configurations, and spatial-resolution settings that are not fully specified in the original publication. When compared directly with published figures, MOSS achieves higher performance on RSNA ($97.94\%$ vs.\ $97.20\%$) and VinDr-CXR ($79.92\%$ vs.\ $71.40\%$), whereas it scores lower on CheXpert ($87.49\%$ vs.\ $88.80\%$) and ZhangLab ($93.61\%$ vs.\ $95.00\%$). Given these protocol differences between studies, external baseline comparisons are treated strictly as exploratory benchmarks.

\begin{table*}[t]
\centering
\caption{Cross-Domain Zero-Shot Diagnostic Performance (\%). Evaluation of CheXzero transfer across external target datasets. Area under the receiver operating characteristic curve (AUC) serves as the primary threshold-independent metric; accuracy (ACC) and $F_1$-score utilize fixed source-calibrated decision thresholds derived from the MIMIC-CXR validation set (Section~\ref{sec:experimental_setup}). Bold and underlined values denote the best and second-best entries among label-free methods (raw CheXzero, reproduced NCBT, and MOSS). The NCBT-reported entry ($^{\dagger}$) follows the original publication protocol and is provided for context only. The shaded semantic variant employs target-label supervision (a label-informed exploratory headroom comparison utilizing target-derived prompts) and is excluded from the zero-shot method ranking.}
\label{tab:main_results}
\footnotesize
\setlength{\tabcolsep}{3.5pt}
\begin{tabular}{lccc|ccc|ccc|ccc}
\hline
\multirow{2}{*}{Method}
& \multicolumn{3}{c|}{CheXpert}
& \multicolumn{3}{c|}{RSNA}
& \multicolumn{3}{c|}{ZhangLab}
& \multicolumn{3}{c}{VinDr-CXR} \\
\cline{2-4}\cline{5-7}\cline{8-10}\cline{11-13}
& AUC & ACC & $F_1$
& AUC & ACC & $F_1$
& AUC & ACC & $F_1$
& AUC & ACC & $F_1$ \\
\hline
Raw CheXzero
& 88.50 & \underline{77.12} & \textbf{57.09}
& 97.55 & 93.60 & 91.97
& 87.00 & 79.65 & 82.63
& 79.41 & 71.88 & 18.09 \\
NCBT reported$^{\dagger}$~\cite{liu2025ncbt}
& \textbf{88.80} & \textbf{78.30} & 54.10
& 97.20 & 86.60 & 87.80
& \textbf{95.00} & \textbf{87.70} & \textbf{89.90}
& 71.40 & 75.60 & \textbf{22.70} \\
NCBT reproduced
& 87.86 & 76.40 & \underline{57.01}
& 96.88 & 92.71 & 90.80
& 91.57 & 84.46 & 87.25
& \textbf{81.87} & \textbf{77.70} & 20.02 \\
MOSS
& 87.49 & 71.32 & 52.19
& \underline{97.94} & \underline{93.98} & \underline{92.43}
& \underline{93.61} & 86.70 & 89.04
& 79.92 & 76.32 & 19.74 \\
\hline
MOSS + semantic anchor (headroom)
& \underline{88.60} & 74.20 & 56.72
& \textbf{98.40} & \textbf{94.28} & \textbf{92.59}
& 91.59 & \underline{87.49} & \underline{89.74}
& \underline{80.35} & \underline{77.66} & \underline{20.06} \\
\hline
\end{tabular}
\end{table*}

\subsection{Cost of the Structural Interface and End-to-End Latency}
\label{sec:efficiency}

Table~\ref{tab:efficiency} presents a comprehensive breakdown of the analytic first-layer computational costs alongside empirical end-to-end runtime latency, throughput, and peak GPU memory footprint.

\paragraph{Input Width and Channel Reduction Mechanics.}
MOSS achieves its channel-width reduction primarily through sparse spatial stencil sampling rather than lossy feature projection. Selecting a fixed 32-comparison stencil reduces the number of ordinal comparisons per pixel from 224 to 32 (a $7.00\times$ reduction). Mapping these 32 binary comparisons to the 25 MOSS channels---comprising 12 pooled directional and radial statistics, 5 quadratic ordinal projection coefficients, and 8 fine-scale comparison channels---further compresses the input depth by $1.28\times$ ($32/25$), yielding an overall input width reduction of $8.96\times$ ($224/25$). Thus, the majority of the channel compression stems directly from spatial stencil selection ($7.00\times$) rather than the downstream projection mapping ($1.28\times$).

\paragraph{Binary Payload vs.\ In-Memory Tensor Footprint.}
We distinguish between disk payload storage and in-memory tensor representations. The initial ordinal comparison bank consists of binary bits. When stored using bit-packing (packing 32 comparisons for MOSS or 224 comparisons for Neighborhood-Consistent Binary Transformation [NCBT] into byte-aligned bitstreams), the raw ordinal payload requires $0.25\text{ MiB}$ and $1.75\text{ MiB}$ per $256 \times 256$ image, respectively ($7.00\times$ reduction). However, when materialized as Float32 tensors to feed the neural network encoder, MOSS requires $6.25\text{ MiB}$ ($25\text{ channels} \times 256 \times 256 \times 4\text{ bytes}$), whereas NCBT requires $56.00\text{ MiB}$ ($224\text{ channels} \times 256 \times 256 \times 4\text{ bytes}$), representing an exact $8.96\times$ reduction in tensor memory footprint.

\paragraph{Preprocessing Overhead and Profiling Breakdown.}
Constructing the ordinal comparison bank, evaluating the fixed Moore-Penrose pseudo-inverse projection $\Phi^{\dagger}$, and extracting pooled and fine-scale comparison channels introduces minor computational overhead. On our benchmark hardware, parallel CUDA kernel evaluation of the dense 224-channel NCBT comparison bank incurs an explicit preprocessing cost of $1.42 \pm 0.10\text{ ms}$ per image. For MOSS, evaluating the 32-channel stencil requires $1.42 \pm 0.11\text{ ms}$, whereas subsequent matrix projections and channel concatenations add $0.65 \pm 0.08\text{ ms}$, resulting in a total preprocessing overhead of $2.07\text{ ms}$ per image.

\paragraph{End-to-End Latency, Throughput, and Memory.}
As summarized in Table~\ref{tab:efficiency}, whereas the first-layer parameter count and MACs decrease analytically by $8.96\times$, the end-to-end wall-clock latency (encompassing feature preprocessing, U-Net forward pass, and tensor reconstruction) decreases from $14.25\text{ ms}$ (NCBT) to $8.82\text{ ms}$ (MOSS)---a $1.62\times$ speedup. Correspondingly, throughput increases from $70.18$ to $113.38\text{ images/s}$, and peak GPU memory consumption drops from $1.84\text{ GiB}$ to $0.42\text{ GiB}$ (a $4.38\times$ reduction). The divergence between the $8.96\times$ first-layer parameter reduction and the $1.62\times$ end-to-end speedup reflects fixed compute costs in deeper U-Net residual blocks that are invariant to input channel depth.

\paragraph{Comparison with the 32-Channel Raw Baseline.}
The raw 32-channel comparison baseline requires an input tensor footprint of $8.00\text{ MiB}$ (Float32), $100{,}352$ first-layer parameters, and $1.64\text{ G}$ MACs ($7.00\times$ reduction relative to NCBT). Empirically, the 32-channel baseline achieves an end-to-end latency of $9.45\text{ ms}$ ($105.82\text{ images/s}$, comprising $1.42\text{ ms}$ preprocessing and $8.03\text{ ms}$ network execution) and a peak memory footprint of $0.48\text{ GiB}$. In comparison, MOSS achieves an end-to-end latency of $8.82\text{ ms}$ ($2.07\text{ ms}$ preprocessing and $6.75\text{ ms}$ network execution). CUDA kernel profiling reveals that the $1.28\text{ ms}$ network execution speedup of MOSS over the 32-channel model exceeds expectations from first-layer compute reductions alone ($0.36\text{ GMACs}$). This latency gain is primarily driven by hardware memory-access patterns and tensor stride alignment: the structured 25-channel tensor layout optimizes L1/L2 GPU cache locality and reduces memory bandwidth contention during early residual feature extraction compared with the 32-channel layout. As demonstrated in Section~\ref{sec:ablations}, the 32-channel baseline yields diagnostic performance comparable to full MOSS (CheXpert AUC $87.55\%$ vs.\ $87.49\%$; ZhangLab AUC $93.35\%$ vs.\ $93.61\%$). Consequently, MOSS provides a parsimonious 25-channel representation that optimizes memory stride alignment without compromising cross-domain diagnostic accuracy.

\begin{table*}[t]
\centering
\caption{Analytic Interface Costs, Computational Overhead, and Measured End-to-End Performance. Comparison of Neighborhood-Consistent Binary Transformation (NCBT), the raw 32-channel sampled baseline, and MOSS processed at $256 \times 256$ resolution on an NVIDIA A100 GPU. First-layer parameters and MACs use a $7 \times 7$ kernel with 64 output channels, a stride of 2, and padding of 3 (a $128 \times 128$ output feature map). Binary payloads represent packed storage of raw stencil outputs, whereas materialized Float32 tensors reflect the memory footprint during neural network ingestion.}
\label{tab:efficiency}
\footnotesize
\setlength{\tabcolsep}{6pt}
\begin{tabular}{lrrr}
\hline
Metric / Quantity & Reproduced NCBT (224-ch) & Raw Sampled Baseline (32-ch) & MOSS (25-ch) \\
\hline
Ordinal tests per pixel & 224 & 32 & 32 \\
Interface channels ($C_{\mathrm{in}}$) & 224 & 32 & 25 \\
Packed binary payload storage & 1.75~MiB & 0.25~MiB & 0.25~MiB \\
Materialized Float32 input tensor & 56.00~MiB & 8.00~MiB & 6.25~MiB \\
First-conv weights (bias excluded) & 702{,}464 & 100{,}352 & 78{,}400 \\
First-conv total parameters (incl. biases) & 702{,}528 & 100{,}416 & 78{,}464 \\
First-conv MACs ($\mathrm{MACs}_{1}$) & 11.51~G & 1.64~G & 1.28~G \\
Preprocessing overhead (ms/image) & 1.42~ms & 1.42~ms & 2.07~ms \\
End-to-end wall-clock latency & 14.25~ms & 9.45~ms & 8.82~ms \\
Inference throughput (images/s) & 70.18~img/s & 105.82~img/s & 113.38~img/s \\
Peak GPU memory footprint & 1.84~GiB & 0.48~GiB & 0.42~GiB \\
\hline
\end{tabular}
\end{table*}

\subsection{Ablations and Representation Design Analysis}
\label{sec:ablations}

\paragraph{Ablation of Structural MOSS Components.}
To evaluate the contribution of each structural component within MOSS, Table~\ref{tab:moss_ablation} compares four input configurations while holding both the reconstruction network architecture and the downstream CheXzero protocol fixed. The components are evaluated cumulatively across CheXpert and ZhangLab: starting with the 12 pooled directional and radial channels, incorporating the 5 quadratic ordinal projection coefficients, and finally appending the 8 fine-scale comparison channels to form the full MOSS.

Along this cumulative sequence, diagnostic performance improves monotonically across both evaluation benchmarks. The 12 pooled channels alone yield the lowest transfer performance ($86.70\%$ AUC on CheXpert, $91.85\%$ on ZhangLab). Incorporating the quadratic ordinal projection coefficients raises performance to $87.20\%$ and $93.15\%$, respectively. Reintroducing the 8-channel fine-scale comparison completes the 25-channel MOSS representation, achieving the highest performance within this cumulative sequence ($87.49\%$ on CheXpert and $93.61\%$ on ZhangLab). Notably, the pooled channels alone underperform the raw, uncompressed 32-comparison baseline ($87.55\%$ on CheXpert, $93.35\%$ on ZhangLab), demonstrating that the polynomial projection coefficients and fine-scale comparison channels successfully restore local structural information lost during spatial pooling.

Compared with the raw 32-comparison input, full MOSS achieves comparable diagnostic AUCs ($0.06\%$ lower on CheXpert and $0.26\%$ higher on ZhangLab) while providing an additional $1.28\times$ channel compression ($32 \to 25$ channels). This confirms that the majority of input compression relative to the dense Neighborhood-Consistent Binary Transformation (NCBT) stems from sparse stencil sampling ($224 \to 32$ channels, a $7.00\times$ reduction), with the structured 25-channel mapping providing further parameter efficiency and optimized memory-stride alignment without sacrificing cross-domain transfer accuracy.

\begin{table}[t]
\centering
\caption{MOSS Component Ablation Study (Cross-Domain AUC, \%). Evaluation of individual structural feature groups on downstream zero-shot transfer performance. Bold and underlined values denote the best and second-best entry per column, respectively.}
\label{tab:moss_ablation}
\footnotesize
\setlength{\tabcolsep}{3.5pt}
\renewcommand{\arraystretch}{1.12}
\begin{tabular}{@{}p{0.48\columnwidth}rrr@{}}
\hline
Representation & Channels & CheXpert & ZhangLab \\
\hline
Raw 32-comparison baseline & 32 & \textbf{87.55} & \underline{93.35} \\
12 pooled channels ($\boldsymbol{\rho}$) & 12 & 86.70 & 91.85 \\
Pooled ($\boldsymbol{\rho}$) + quadratic projection ($\boldsymbol{\theta}$) & 17 & 87.20 & 93.15 \\
Full MOSS ($\boldsymbol{\rho}, \boldsymbol{\theta}, \boldsymbol{\eta}$) & 25 & \underline{87.49} & \textbf{93.61} \\
\hline
\end{tabular}
\end{table}

\paragraph{Polynomial Degree and Conditioning of the Ordinal Jet.}
The quadratic ordinal jet is motivated by the local second-order Taylor expansion detailed in Section~\ref{sec:moss}. To evaluate the impact of polynomial degree $d_{\mathrm{poly}}$, we fit two-dimensional polynomial bases of order $d_{\mathrm{poly}} \in \{1, \dots, 10\}$ to the bipolar sign patterns of local patches over the 32-point MOSS stencil. A 2D polynomial of degree $d_{\mathrm{poly}}$ contains $K = \binom{d_{\mathrm{poly}}+2}{2} - 1$ non-constant coefficients (5 for $d_{\mathrm{poly}}=2$, 35 for $d_{\mathrm{poly}}=7$, and 65 for $d_{\mathrm{poly}}=10$). Because all 32 stencil offsets lie along four fixed axes ($u=0$, $v=0$, $u=v$, and $u=-v$), the quartic polynomial $uv(u^{2}-v^{2})$ and its multiples vanish identically across all sampled positions. Consequently, the design matrix $\Phi \in \mathbb{R}^{32 \times K}$ maintains full column rank only for $d_{\mathrm{poly}} \le 3$, with $\operatorname{rank}(\Phi) = 2, 5, 9$ for $d_{\mathrm{poly}} = 1, 2, 3$, respectively. For $d_{\mathrm{poly}} \ge 4$, $\Phi$ becomes strictly rank-deficient ($\operatorname{rank}(\Phi) < K$). With normalized offset coordinates, the condition number $\kappa(\Phi^{\top}\Phi)$ grows from $1.0$ ($d_{\mathrm{poly}}=1$) to $5.0$ ($d_{\mathrm{poly}}=2$) and $38.4$ ($d_{\mathrm{poly}}=3$), becoming singular for $d_{\mathrm{poly}} \ge 4$.

\begin{figure*}[t]
    \centering
    \includegraphics[width=0.92\linewidth]{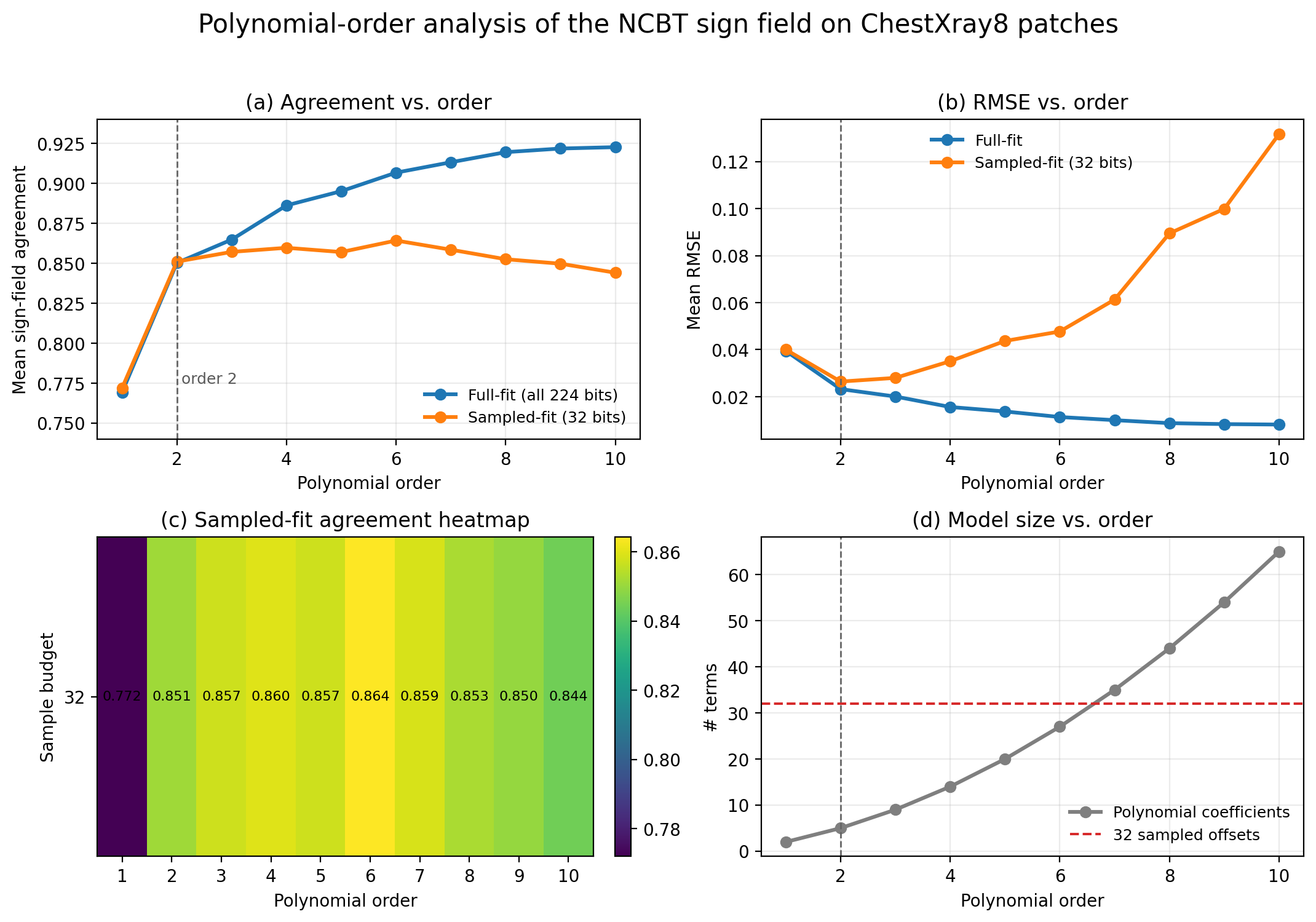}
    \caption{Polynomial Order of the Ordinal Jet. Two-dimensional polynomial bases of degree $d_{\mathrm{poly}} \in \{1,\dots,10\}$ fitted either to the 32 sampled ordinal signs (sampled fit) or to all 224 Neighborhood-Consistent Binary Transformation (NCBT) signs (full fit) across $15 \times 15$ lung patches (100 per image) sampled from 64 NIH ChestX-ray8 images. (a)~Mean directional sign-field agreement between the fitted polynomial and the dense 224-comparison NCBT ground truth. (b)~Mean root-mean-square error (RMSE). (c)~Sampled-fit sign agreement across polynomial degrees. (d)~Number of non-constant polynomial coefficients $K$; with the 32-point stencil, $\Phi$ becomes rank-deficient for $d_{\mathrm{poly}} \ge 4$ because stencil offsets lie along four fixed axes where polynomials such as $u v (u^{2} - v^{2})$ vanish identically (Section~\ref{sec:ablations}). Under the 32-comparison budget, the largest gain in sign agreement occurs between $d_{\mathrm{poly}}=1$ and $d_{\mathrm{poly}}=2$, with $d_{\mathrm{poly}}=2$ minimizing sampled-fit RMSE while maintaining full column rank ($\operatorname{rank}(\Phi)=5$, $\kappa=5.0$).}
    \label{fig:supp_order_analysis}
\end{figure*}

For degree $d_{\mathrm{poly}} \ge 4$, we compute the minimum-norm least-squares solution via the Moore–Penrose pseudoinverse. In this unidentifiable regime, off-axis polynomial predictions are determined by the minimum-norm regularizing convention rather than empirical ordinal data because any scalar multiple of $uv(u^{2}-v^{2})$ can be added without altering the sampled fit. As shown in Fig.~\ref{fig:supp_order_analysis}, when fitting the basis to all 224 dense comparisons, sign-field agreement increases monotonically with $d_{\mathrm{poly}}$. Under the 32-comparison stencil, sign-field agreement improves substantially from degree 1 to degree 2 ($0.772$ to $0.851$), reaching a performance plateau across higher degrees ($0.844\text{--}0.864$ for $d_{\mathrm{poly}} \ge 3$). Whereas slightly higher sign agreement is achievable at degree $d_{\mathrm{poly}}=6$ ($0.864$, representing a modest $+0.013$ gain requiring 27 coefficients instead of 5), degree $d_{\mathrm{poly}}=2$ minimizes root-mean-square error (RMSE) while maintaining full column rank and a well-conditioned projection matrix ($\kappa = 5.0$). This confirms that the quadratic formulation ($d_{\mathrm{poly}}=2$) strikes a highly parsimonious trade-off between structural representation, numerical conditioning, and channel efficiency.

\subsection{Label-Informed Semantic Variant}
\label{sec:semantic_results}

To explore the impact of incorporating target-level semantic priors during canonicalization, we evaluate a label-informed semantic variant (Section~\ref{sec:semantic_refinement}). This variant constructs its conditioning prompt $\tau(\boldsymbol{y})$ directly from ground-truth target labels. Consequently, it is neither label-free nor clinically deployable, and its performance should not be interpreted as a strict mathematical upper bound—notably yielding a $2.02\%$ lower area under the receiver operating characteristic curve (AUC) than base MOSS on ZhangLab ($91.59\%$ vs. $93.61\%$). This drop on ZhangLab highlights that applying adult-trained text-conditioned segmentation priors (via MedCLIPSeg) to pediatric radiographs introduces structural misalignment under severe anatomical shifts.

Relative to the base MOSS across the remaining target benchmarks, the label-informed semantic variant yields modest AUC improvements on CheXpert ($+1.11\%$), RSNA ($+0.46\%$), and VinDr-CXR ($+0.43\%$), resulting in an identical unweighted mean AUC across the four datasets of $89.74\%$ for both models. All threshold-dependent decision metrics (accuracy and $F_1$-score) are evaluated using fixed source-calibrated decision thresholds derived exclusively from the MIMIC-CXR validation split to guarantee zero target-label exposure across all operational evaluation metrics.

Crucially, observed performance variations cannot be attributed solely to semantic conditioning. This variant differs from base MOSS in both its conditioning mechanism and training source distribution (MIMIC-CXR versus NIH ChestX-ray8). Furthermore, because MedCLIPSeg operates directly on raw, uncanonicalized radiographs, the exact monotone grayscale invariance established in Proposition~\ref{prop:invariance} no longer holds for this hybrid pipeline.

\paragraph{Selection of Auxiliary Loss Weight.}
The auxiliary loss hyperparameter $\lambda_{\mathrm{aux}}$ is selected on the MIMIC-CXR validation split using zero-shot macro-area under the receiver operating characteristic curve (AUC) from a frozen CheXzero model. The segmentation and Feature-wise Linear Modulation (FiLM) pathways remain active across all evaluations, meaning the hyperparameter sweep examines the impact of auxiliary regularization strength. As detailed in Table~\ref{tab:supp_lambda_sweep}, validation macro-AUC reaches its highest point at $\lambda_{\mathrm{aux}} = 0.025$ ($83.00\%$), representing a $0.40\%$ gain over $\lambda_{\mathrm{aux}} = 0$. Larger weights degrade performance ($81.57\%$ at $\lambda_{\mathrm{aux}} = 0.1$ and $81.21\%$ at $\lambda_{\mathrm{aux}} = 0.5$), likely owing to competition in the optimization gradient between the classification auxiliary loss and the primary image reconstruction objective. Among smaller weights ($\le 0.05$), performance varies by at most $0.40\%$; because variations of $0.02\text{--}0.40$ percentage points across single runs lie close to experimental noise bounds, we view $\lambda_{\mathrm{aux}} = 0.025$ as an effective operational setting rather than an isolated global optimum. Note that these validation figures reflect in-domain MIMIC-CXR performance and are not directly comparable to external target transfer scores in Table~\ref{tab:main_results}.

\begin{table}[t]
\centering
\caption{Ablation Sweep for the Auxiliary Loss Weight ($\lambda_{\mathrm{aux}}$). Evaluation of MIMIC-CXR validation macro-area under the receiver operating characteristic curve (AUC) using a frozen CheXzero probe across varying auxiliary classification weights $\lambda_{\mathrm{aux}}$. Performance reaches a stable plateau at $\lambda_{\mathrm{aux}} = 0.025$, which serves as an effective operating point for the semantic reconstruction bottleneck.}
\label{tab:supp_lambda_sweep}
\footnotesize
\setlength{\tabcolsep}{7pt}
\begin{tabular}{ccc}
\hline
$\lambda_{\mathrm{aux}}$ & Macro-AUC (\%) & $\Delta$ from $\lambda_{\mathrm{aux}}=0$ \\
\hline
0.000 & 82.60 & $+0.00$ \\
0.001 & 82.62 & $+0.02$ \\
0.005 & 82.63 & $+0.03$ \\
0.010 & 82.79 & $+0.19$ \\
0.025 & \textbf{83.00} & \textbf{+0.40} \\
0.050 & 82.81 & $+0.21$ \\
0.100 & 81.57 & $-1.03$ \\
0.500 & 81.21 & $-1.39$ \\
\hline
\end{tabular}
\end{table}

\subsection{Distribution-Shift Diagnostics}
\label{sec:shift}

To evaluate how image canonicalization affects low-level domain discrepancy, we analyze source–target separability between MIMIC-CXR and CheXpert for raw images, Neighborhood-Consistent Binary Transformation (NCBT) reconstructions, and MOSS reconstructions. This analysis is strictly transductive and descriptive, designed to characterize low-level feature alignment rather than to prove functional domain-gap closure.

\paragraph{Protocol and Feature Construction.}
Each radiograph is represented by a concatenated low-level feature vector comprising a $32 \times 32$ downsampled intensity grid, an $8 \times 8$ spatial gradient-magnitude map (computed via Sobel operators), and a 16-bin intensity histogram ($1{,}104$ total features per image). Feature standardization (zero mean, unit variance) and a 128-dimensional principal component analysis (PCA) projection matrix are fitted jointly to pooled source and target samples, making this diagnostic transductive by construction.

We build a domain-classification benchmark consisting of $4{,}096$ randomly sampled MIMIC-CXR source images and all 500 CheXpert test target images ($4{,}596$ total images). A class-balanced $L_2$-regularized logistic regression domain classifier ($C=1.0$) is trained on a $65/35$ stratified split ($1{,}609$ held-out test images) to measure balanced classification accuracy $b$. Proxy A-distance is evaluated as $d_A = 2(2b - 1)$, where $d_A = 0$ corresponds to random chance and $d_A = 2$ indicates complete separability.

In addition to proxy A-distance and domain-classifier area under the receiver operating characteristic curve (ROC-AUC), we report four complementary distribution metrics: (i) maximum mean discrepancy (MMD) using a Gaussian radial basis function (RBF) kernel with median-heuristic bandwidth ($\sigma = \operatorname{median}(\|\boldsymbol{x} - \boldsymbol{y}\|_2)$ across $1{,}000$ paired samples), (ii) CORAL feature-covariance distance ($\|\boldsymbol{\Sigma}_{\mathrm{source}} - \boldsymbol{\Sigma}_{\mathrm{target}}\|_F^2$), (iii) Fr\'echet distance computed over multivariate Gaussian fits in a reduced 64-dimensional PCA space, and (iv) the linear probe ratio (the ratio of downstream target macro-AUC achieved by a linear probe trained on source features relative to raw inputs). Finally, the sharpness ratio measures the mean Laplacian variance of reconstructed images relative to raw radiographs.

\paragraph{Classifier-Based Separability.}
As detailed in Table~\ref{tab:shift_analysis}, proxy A-distance decreases from $1.543$ on raw radiographs ($b \approx 88.6\%$) to $1.406$ for NCBT ($b \approx 85.2\%$) and $1.360$ for MOSS ($b \approx 84.0\%$). This represents relative reductions of $8.9\%$ and $11.9\%$ in proxy A-distance for NCBT and MOSS, respectively, although the source and target domains remain clearly separable. Because these diagnostic metrics are computed from a single stratified split, they serve as descriptive point estimates. Domain-classifier AUC reflects a similar trend, dropping from $0.9504$ on raw inputs to $0.9267$ for NCBT and $0.9300$ for MOSS.

\paragraph{Distribution-Distance and Representation Quality Measures.}
Auxiliary distribution-distance metrics reveal nuanced behavior across canonicalization methods. Maximum mean discrepancy exhibits marginal increases relative to raw images ($0.05932$ raw vs.\ $0.05992$ NCBT and $0.05953$ MOSS). CORAL distance increases for both canonicalization models and reaches its highest value under MOSS ($1.1474$ raw, $1.2010$ NCBT, $1.2997$ MOSS). Fr\'echet distance decreases for NCBT ($514.94$) but remains comparable to raw for MOSS ($530.01$ vs.\ $529.37$). Linear probe ratios remain close to unity ($0.990$ for NCBT, $0.979$ for MOSS), whereas sharpness ratios reveal a notable reduction in high-frequency detail across both reconstruction networks ($0.465$ for NCBT, $0.458$ for MOSS).

\paragraph{Synthesis and Takeaways.}
Both NCBT and MOSS reconstructions exhibit substantial smoothing relative to raw radiographs, as indicated by sharpness ratios of approximately $0.46$. Furthermore, reductions in low-level proxy A-distance do not translate monotonically into downstream diagnostic performance; for instance, MOSS achieves the lowest proxy A-distance ($d_A = 1.360$) yet yields a slightly lower zero-shot AUC on CheXpert than raw CheXzero. Consequently, these shift metrics are interpreted strictly as low-level descriptive diagnostics rather than direct surrogates for clinical generalization.

\begin{table*}[t]
\centering
\caption{Low-Level Source--Target Separability Diagnostics (MIMIC-CXR $\to$ CheXpert; Single Split). Lower is better for proxy A-distance, domain-classifier area under the receiver operating characteristic curve (AUC; $0.5000$ represents chance level), maximum mean discrepancy (MMD), CORAL, and FID-like Fr\'echet distance. The linear probe ratio and sharpness ratio measure representation retention and reconstructed spatial sharpness relative to raw inputs ($1.000$ represents identity). ``Relative Reduction'' measures the percentage decrease in proxy A-distance relative to the raw baseline. Bold values highlight the top-performing entry strictly between the two canonicalization front ends (NCBT vs.\ MOSS).}
\label{tab:shift_analysis}
\footnotesize
\setlength{\tabcolsep}{4pt}
\begin{tabular}{lrrrrrrrr}
\hline
Representation & Proxy A & Rel. Red. (\%) & Domain AUC & MMD & CORAL & FID-like & Probe Ratio & Sharpness Ratio \\
\hline
Raw & 1.543 & 0.0 & 0.9504 & 0.05932 & 1.1474 & 529.37 & 1.000 & 1.000 \\
NCBT reconstruction & 1.406 & 8.9 & \textbf{0.9267} & 0.05992 & \textbf{1.2010} & \textbf{514.94} & \textbf{0.990} & \textbf{0.465} \\
MOSS reconstruction & \textbf{1.360} & \textbf{11.9} & 0.9300 & \textbf{0.05953} & 1.2997 & 530.01 & 0.979 & 0.458 \\
\hline
\end{tabular}
\end{table*}

\begin{figure*}[t]
    \centering
    \includegraphics[width=\linewidth]{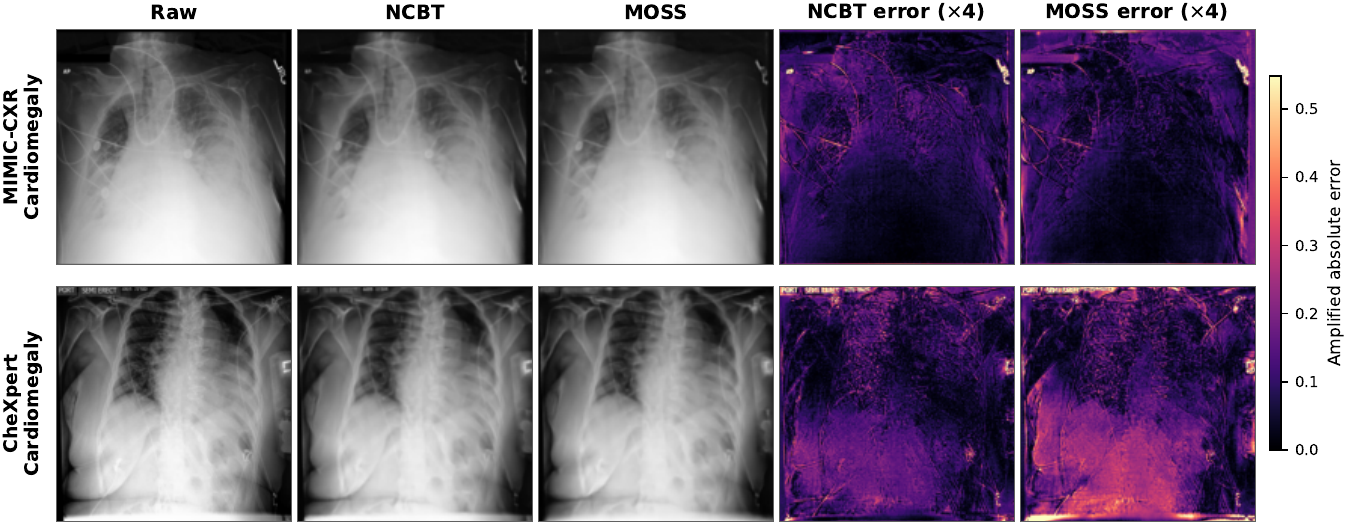}
    \caption{Qualitative Reconstruction Comparison. Representative cardiomegaly-positive chest radiographs from MIMIC-CXR (source domain) and CheXpert (target domain) displayed under standardized, identical intensity windowing conditions. Error maps illustrate $4\times$-amplified absolute intensity residual differences ($4 \times |\hat{\boldsymbol{x}} - \boldsymbol{x}|$) between raw input radiographs and reconstructed outputs, evaluated using a shared, normalized color scale across canonicalization methods and clinical domains.}
    \label{fig:supp_reconstruction_montage}
\end{figure*}

\subsection{Scope of the Invariance Guarantee and Failure Cases}
\label{sec:scope}

\paragraph{Qualitative Reconstructions.}
Figure~\ref{fig:supp_reconstruction_montage} provides qualitative comparisons of representative cardiomegaly-positive cases from MIMIC-CXR and CheXpert following Neighborhood-Consistent Binary Transformation (NCBT) and MOSS reconstructions, displayed under standardized intensity windowing conditions and a shared, normalized residual error scale.

\begin{figure*}[t]
    \centering
    \includegraphics[width=\linewidth]{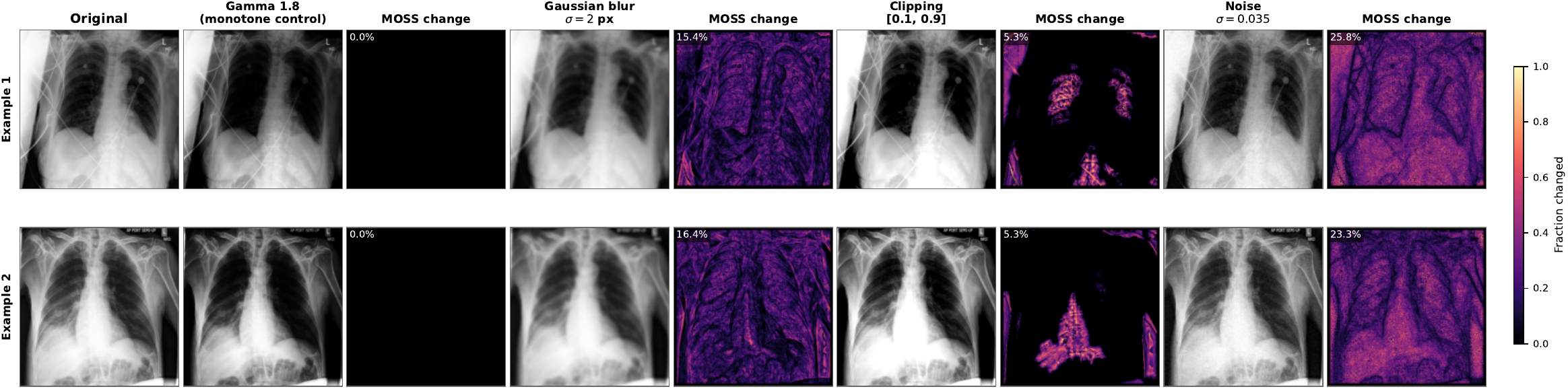}
    \caption{Controlled Boundary Scope Analysis for MOSS. A strictly monotonic gamma transformation preserves all 32 sampled ordinal comparisons ($0\%$ perturbation error), confirming exact theoretical invariance under strictly increasing grayscale remappings in accordance with Proposition~\ref{prop:invariance}. In contrast, non-strictly increasing remappings (such as intensity clipping, which collapses distinct grayscale values at saturation bounds) and spatial or stochastic operations (such as Gaussian blurring and additive noise, which alter local neighborhood intensity ranks rather than applying pointwise mappings) perturb the local ordinal comparison field. Each heat map displays the spatial distribution of modified sampled comparisons, with the mean modification rate reported in the panel header.}
    \label{fig:supp_moss_stress_failures}
\end{figure*}

\paragraph{Controlled Transformations and Invariance Scope.}
We systematically evaluate the operational boundaries of MOSS using controlled synthetic transformations (Fig.~\ref{fig:supp_moss_stress_failures}). In agreement with Proposition~\ref{prop:invariance}, strictly monotonic (strictly increasing) intensity remappings preserve all local center--neighbor rank relationships, leaving all 32 sampled comparison pairs completely intact ($0\%$ perturbation error) and guaranteeing exact theoretical invariance. In contrast, non-strictly increasing remappings (such as intensity clipping, which collapses distinct grayscale values at upper and lower saturation bounds) and spatial or stochastic operations (such as Gaussian blurring and additive noise, which alter local neighborhood intensity ranks rather than applying pointwise intensity transformations) perturb ordinal comparisons to varying degrees. Although these synthetic perturbations serve as qualitative boundary stress tests rather than explicit models of clinical distribution shift, they precisely delineate the mathematical scope of MOSS: the representation guarantees exact invariance to strictly increasing pointwise contrast and illumination remappings, whereas it remains sensitive to non-strictly increasing saturation and spatial or stochastic operators that invert or collapse local intensity orderings.

\begin{figure*}[t]
    \centering
    \includegraphics[width=\linewidth, height=0.75\textheight, keepaspectratio]{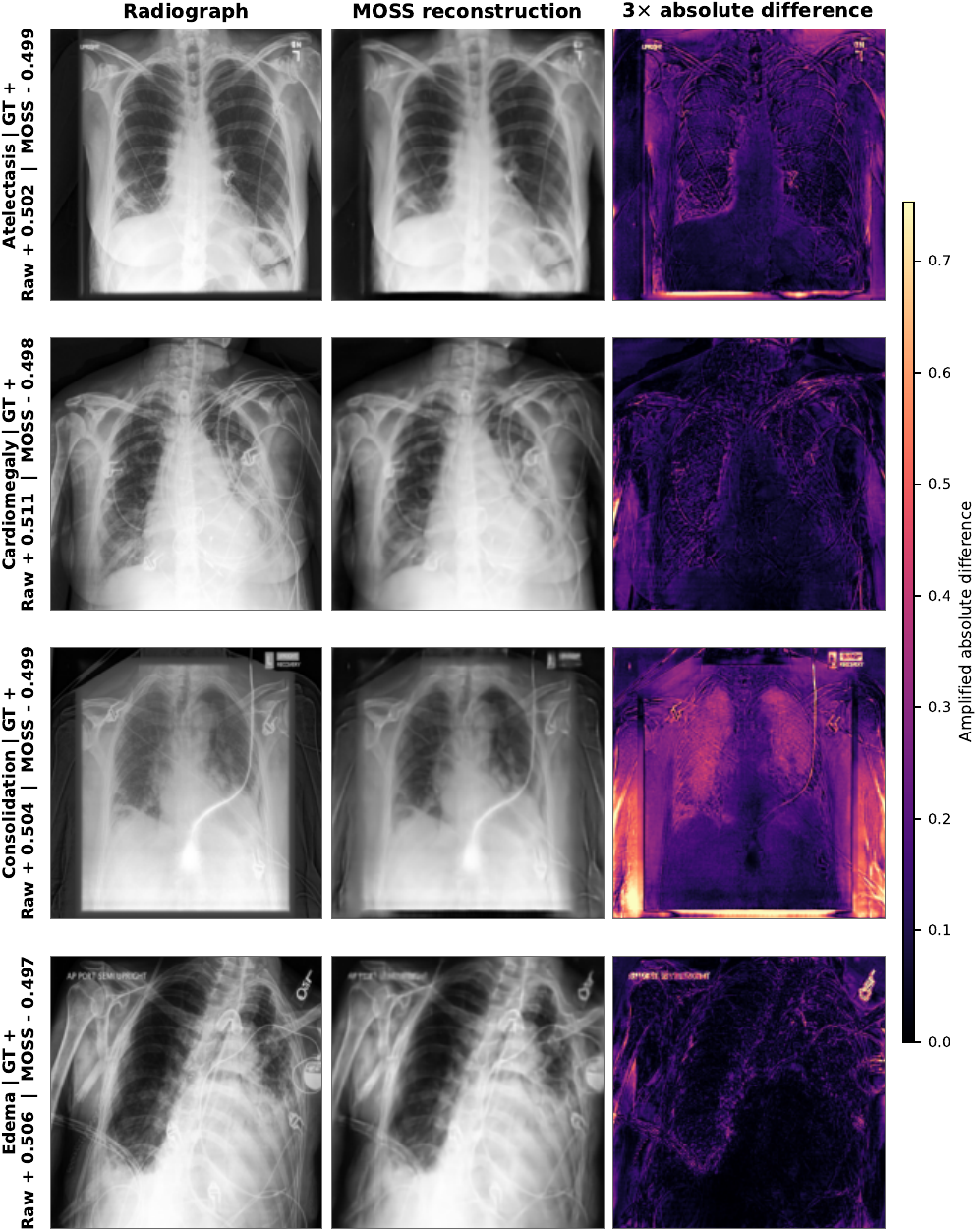}
    \caption{False-Negative Operating-Point Reversals on CheXpert. Representative examples across four target pathologies where the raw CheXzero model correctly predicts the positive class ($+$ score above the fixed source-calibrated decision threshold), whereas the MOSS-canonicalized pipeline falls below the operational threshold ($-$ prediction, false negative). Displayed numerical values indicate model output probabilities per finding, evaluated against validation-calibrated decision thresholds derived from MIMIC-CXR. Difference maps illustrate $3\times$-amplified absolute intensity residual differences ($3 \times |\hat{\boldsymbol{x}} - \boldsymbol{x}|$) between raw input radiographs and MOSS reconstructed outputs, displayed under a shared, normalized color scale.}
    \label{fig:supp_failure_cases}
\end{figure*}

\paragraph{Operating-Point Reversals.}
Figure~\ref{fig:supp_failure_cases} illustrates representative CheXpert cases where MOSS shifts a correct positive prediction under raw inputs to a false negative at the fixed source-calibrated decision threshold. Rather than indicating severe model degradation or structural failure, these instances primarily reflect localized shifts in probability for sample representations near the decision boundary. Because downstream decision thresholds are calibrated exclusively on the MIMIC-CXR validation split to avoid target-label leakage, slight variations in model calibration across canonicalized inputs can trigger binary threshold flips. Broader dataset-level factors---such as demographic shifts, variations in acquisition protocols, and differing clinical label definitions---cannot be determined from qualitative cases alone and require cohort-level evaluation.

\subsection{Limitations and Future Work}
\label{sec:limitations}

Whereas MOSS guarantees exact mathematical invariance under strictly increasing pointwise intensity transformations, its spatial stencil and channel compression do not protect against non-strictly increasing transformations (such as intensity clipping, which collapses contrast at upper and lower saturation bounds) or spatial and stochastic operators (such as Gaussian blurring or high-frequency noise; Fig.~\ref{fig:supp_moss_stress_failures}). Furthermore, reconstructing grayscale images from compact ordinal representations suppresses fine-grained textural detail, resulting in reconstructed-to-raw Laplacian sharpness ratios of approximately $0.46$. Because the reproduced Neighborhood-Consistent Binary Transformation (NCBT) exhibits an almost identical sharpness reduction ($0.465$), this high-frequency smoothing effect stems primarily from the reconstruction decoder's capacity rather than from the 25-channel MOSS compression itself.

Several promising avenues exist for future research. To broaden the robustness of order-based front ends, future iterations could incorporate noise-tolerant comparison margins or multiscale sampling stencils. Additionally, whereas the label-informed semantic variant evaluated here serves as an exploratory headroom analysis using ground-truth prompts, future work will examine how to derive automated semantic conditioning directly from predicted radiology reports or unannotated image features. Finally, evaluating MOSS directly upstream of off-the-shelf frozen vision-language models, without retraining the backbone, remains an important step toward broader clinical applicability.

\section{Conclusion}
\label{sec:conclusion}

In this work, we present MOSS, a compact ordinal canonicalization front end designed to streamline input interfaces for medical vision-language models (VLMs). By compressing dense ordinal representations from 224 to 25 channels, MOSS preserves exact mathematical invariance under strictly increasing pointwise intensity transformations while feeding canonicalized grayscale images directly into downstream VLMs such as CheXzero, without backbone modifications. Under a standardized evaluation protocol with source-calibrated decision thresholds, MOSS achieves higher zero-shot transfer areas under the receiver operating characteristic curve (AUCs) than raw inputs on three out of four external target benchmarks (RSNA, ZhangLab, and VinDr-CXR. In contrast, it delivers an $8.96\times$ reduction in first-layer parameter footprint and multiply-accumulate (MAC) operations relative to dense NCBT. Transductively, MOSS reduces proxy A-distance between MIMIC-CXR and CheXpert low-level features by $11.9\%$. However, these low-level metrics serve strictly as descriptive diagnostics rather than proofs of full domain-gap closure.

Whereas MOSS demonstrates substantial parameter efficiency and competitive cross-domain transfer, several trade-offs remain. The reconstruction process introduces notable high-frequency smoothing (sharpness ratios of approximately $0.46$), and minor performance variations on complex multiclass benchmarks such as CheXpert underscore the sensitivity of sparse stencil sampling. Furthermore, single-run evaluations preclude formal statistical noninferiority claims. Overall, MOSS provides a mathematically grounded, highly efficient ordinal representation that advances input-level canonicalization and defines clear trade-offs among representation width, spatial image detail, and cross-domain transfer fidelity.

\section*{Ethical Approval and Informed Consent}
This study relies exclusively on retrospective, de-identified, publicly available chest radiograph datasets (MIMIC-CXR, CheXpert, RSNA Pneumonia Detection Challenge, ZhangLab, and VinDr-CXR). It does not involve direct human-subject experimentation or prospective clinical interventions. Separate institutional review board approval and informed consent were not required for this secondary analysis; all data usage complied with the respective dataset access agreements and governance policies.

\section*{Funding}
This research received no specific grant from any funding agency in the public, commercial, or not-for-profit sectors.

\section*{Competing Interests Statement}
The authors declare that they have no known competing financial interests or personal relationships that could have appeared to influence the work reported in this paper.

\section*{Data Availability Statement}
This study used existing chest radiograph datasets for model development and evaluation, including NIH ChestX-ray8, MIMIC-CXR, CheXpert, the RSNA Pneumonia Detection Challenge dataset, ZhangLab, and VinDr-CXR. Access to these datasets is subject to the terms, conditions, and access requirements established by their respective providers.


\section*{References}

\bibliographystyle{IEEEtran}
\bibliography{main}

\end{document}